\documentclass{article} %
\usepackage{iclr2025_conference,times}

\usepackage{arxiv}

\usepackage[utf8]{inputenc} %
\usepackage[T1]{fontenc}    %
\usepackage{hyperref}
\usepackage{url}            %
\usepackage{booktabs}       %
\usepackage{amsfonts}       %
\usepackage{nicefrac}       %
\usepackage{microtype}      %
\usepackage{xcolor}         %
\usepackage{adjustbox}
\usepackage{graphicx}
\usepackage{subcaption}
\usepackage{amsmath}
\usepackage{amssymb}
\usepackage{mathtools}
\usepackage{amsthm}
\usepackage[capitalize,noabbrev]{cleveref}
\usepackage{fontawesome}
\usepackage{bm}
\usepackage{tcolorbox}
\usepackage{wrapfig}
\usepackage{placeins}
\usepackage{multirow}
\usepackage{makecell}
\usepackage{xspace}
\usepackage{colortbl}
\usepackage{pifont}
\usepackage{caption}
\newcommand{\eg}{\textit{e.g.}\@\xspace}
\newcommand{\ie}{\textit{i.e.}\@\xspace}

\newcommand{\ours}{PodeRUA\xspace}
\newcommand{\oursmodel}{PodeRUA-2B\xspace}
\newcommand{\libero}{LIBERO\xspace}
\newcommand{\liberopro}{LIBERO-PRO\xspace}
\newcommand{\robodojo}{RoboDojo\xspace}

\newcommand{\bK}{\mathbf{K}}
\newcommand{\bT}{\mathbf{T}}
\newcommand{\bR}{\mathbf{R}}
\newcommand{\bt}{\mathbf{t}}

\newcommand{\bp}{\mathbf{p}}
\newcommand{\bq}{\mathbf{q}}

\newcommand{\bdelta}{\bm{\delta}}
\newcommand{\bTheta}{\bm{\Theta}}

\makeatletter
\newcommand{\dashedvrule}{%
  \smash{\raisebox{-\dp\@arstrutbox}{%
    \vbox to \dimexpr\ht\@arstrutbox+\dp\@arstrutbox\relax{%
      \cleaders\vbox to 2.35pt{\vss\hrule height 1.4pt depth 0pt width \arrayrulewidth\vss}\vfill
    }%
  }}%
}
\makeatother

\definecolor{podeteal}{HTML}{0D9488}
\definecolor{podetealink}{HTML}{0B6B62}
\definecolor{podeamberink}{HTML}{A35200}
\definecolor{poderoseink}{HTML}{B4123A}
\definecolor{podemute}{HTML}{64748B}
\definecolor{cmarkgreen}{HTML}{0B6B62}
\definecolor{xmarkred}{HTML}{B4123A}
\definecolor{vlarow}{HTML}{F1F5F9}
\definecolor{agentrow}{HTML}{F4F2FB}
\definecolor{coderow}{HTML}{FDF6EA}
\definecolor{oursrow}{HTML}{E3F4F0}
\definecolor{budgetrow}{HTML}{F6F9F8}
\definecolor{syninput}{HTML}{F1F5F9}
\definecolor{synpixel}{HTML}{FFEFD2}
\definecolor{syndepth}{HTML}{EEF2F6}
\definecolor{synoffset}{HTML}{D5F2EC}
\definecolor{synoutput}{HTML}{E3F4F0}

\newcommand{\cmark}{\textcolor{cmarkgreen}{\ding{51}}}
\newcommand{\xmark}{\textcolor{xmarkred}{\ding{55}}}
\newcommand{\best}[1]{\textbf{#1}}
\newcommand{\second}[1]{\underline{#1}}
\newlength{\propcolw}
\newcolumntype{P}{>{\centering\arraybackslash}p{\propcolw}}

\newcommand{\twolinel}[2]{\begin{tabular}[c]{@{}l@{}}#1\\#2\end{tabular}}
\newcommand{\propheadfont}{\fontsize{6.8}{7.6}\selectfont}
\newcommand{\prophead}[1]{{\propheadfont\renewcommand{\arraystretch}{0.85}\begin{tabular}[b]{@{}c@{}}#1\end{tabular}}}
\newcommand{\methodcite}[2]{\ensuremath{\vcenter{\offinterlineskip\kern0.6pt\hbox{\vrule width0pt height6.2pt depth2.0pt\relax #1}\hbox{\vrule width0pt height5.0pt depth1.7pt\relax\propheadfont\citep{#2}}\kern0.6pt}}}

\crefname{table}{Table}{Tables}
\Crefname{table}{Table}{Tables}
\crefname{section}{Sec.}{Secs.}
\Crefname{section}{Sec.}{Secs.}
\crefname{subsection}{Sec.}{Secs.}
\Crefname{subsection}{Sec.}{Secs.}
\crefname{subsubsection}{Sec.}{Secs.}
\Crefname{subsubsection}{Sec.}{Secs.}
\crefname{figure}{Fig.}{Figs.}
\Crefname{figure}{Fig.}{Figs.}
\crefname{equation}{Eq.}{Eqs.}
\Crefname{equation}{Eq.}{Eqs.}
\crefname{appendix}{App.}{Apps.}
\Crefname{appendix}{App.}{Apps.}
\crefname{subappendix}{App.}{Apps.}
\Crefname{subappendix}{App.}{Apps.}
\crefname{subsubappendix}{App.}{Apps.}
\Crefname{subsubappendix}{App.}{Apps.}

\defcitealias{physicalrsi2026}{MMLab et al., 2026}

\makeatletter
\newcommand{\pode@smalldisplay}{\fontsize{9}{11}\selectfont
  \abovedisplayskip 6\p@ \@plus 1.5\p@ \@minus 4\p@
  \abovedisplayshortskip \z@ \@plus 2\p@
  \belowdisplayskip \abovedisplayskip
  \belowdisplayshortskip 3\p@ \@plus 2\p@ \@minus 2\p@}
\AddToHook{env/equation/begin}{\pode@smalldisplay}
\AddToHook{env/equation*/begin}{\pode@smalldisplay}
\AddToHook{env/align/begin}{\pode@smalldisplay}
\AddToHook{env/align*/begin}{\pode@smalldisplay}
\makeatother
\DeclareMathSizes{6.8}{6.8}{5}{5}

\title{
\texorpdfstring{\ours}{PodeRUA}: Pointing and Coding Turn Small VLMs into Robot-Use Agents
}

\author{Chongyu Fan$^{\dag}$ ~~Gaowen Liu$^{\ddag}$ ~~Ramana Rao Kompella$^{\ddag}$ ~~Sijia Liu$^{\dag,\S}$\\
  $^\dag$Michigan State University ~~$^\ddag$Cisco ~~$^\S$IBM Research
}
\date{}

\begin{document}
\everydisplay\expandafter{\the\everydisplay\baselineskip=10pt\relax\normalbaselineskip=10pt\relax\setbox\strutbox\hbox{\vrule height 7pt depth 3pt width 0pt}}%

\pagestyle{fancy}
\fancyhf{}
\cfoot{\thepage}

\maketitle

\vspace{-14mm}
\begin{center}
\href{https://chongyu-fan.netlify.app/posts/poderua/}{\faGlobe\ \texttt{Project Page}}
\quad\textbar\quad \href{https://github.com/OPTML-Group/PodeRUA}{\faGithub\ \texttt{Code}}
\quad\textbar\quad \href{https://huggingface.co/collections/OPTML-Group/poderua}{\faCube\ \texttt{Model}}
\end{center}
\vspace{2mm}

\begin{abstract}
Enabling robots to perform long-horizon manipulation requires combining high-level visual-language reasoning with low-level control. End-to-end policies, \ie, vision-language-action models (VLAs) and world-action models (WAMs), entangle 3D geometry and kinematics inside their weights and degrade under spatial perturbations. Frontier-model agents incur high API costs and latency. Compact vision-language model (VLM) agents rely on external SAM 3 detectors and auxiliary VLAs, or discretize outputs into coarse step tokens. We introduce \ours, a robot-use agent (RUA) built on code at every stage. Its 2B VLM, \oursmodel, runs without external detectors or frontier models. \textit{The agent acts in code}: Every turn, \oursmodel writes a Python cell that predicts 2D positions in the camera image and 3D offsets as arguments to harness primitives. The harness has 9 primitives in three modules (\textit{state manager}, \textit{3D vision solver}, and \textit{motion controller}). It deprojects 2D positions to 3D points, switches between global and wrist cameras, and keeps the code history across turns. \textit{Code also writes its training data}: \textit{Code engines}, one per task cluster, convert offline simulator rollouts into multi-turn Python cells without frontier-model calls.
\textit{Code further accelerates inference}: A smaller vocabulary, 8-bit quantization, and code-template-based speculative decoding reduce per-turn latency from $1.17$\,s to $0.22$\,s on a single GPU without sacrificing success rate. As a result, a successful episode requires less model inference time ($0.6$\,s) than VLAs such as $\pi_{0.5}$ ($4.1$\,s).
Across 82 tasks, \oursmodel reaches $90.2\%$ success on \libero and retains $58.7\%$ on the perturbed \liberopro suites, where the compared end-to-end policies retain at most $50.0\%$. On bimanual \robodojo, it reaches $30.1\%$, ahead of $\pi_{0.5}$ ($6.9\%$). On a real Franka arm, it succeeds in $84.4\%$ of trials over three tasks.\looseness=-1
\end{abstract}

\section{Introduction}
\label{sec:intro}

\begin{figure*}[!t]
  \centering
  \includegraphics[width=\textwidth]{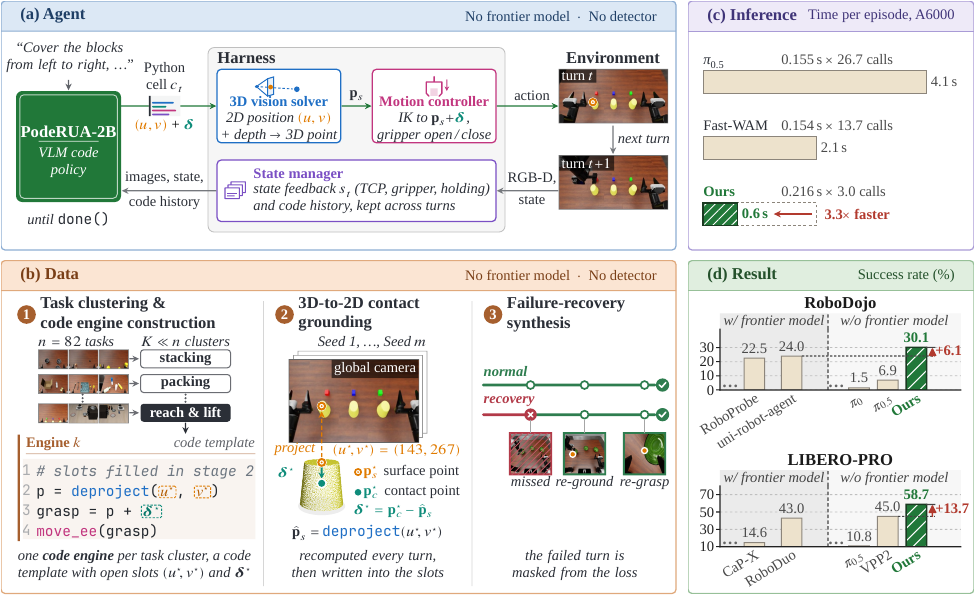}
  \caption{\footnotesize Overview of \ours. \textbf{(a)} Code-writing agent: Each turn, \oursmodel writes one Python cell that points at a 2D position and sets a 3D offset; \textbf{(b)} Code-engine training data: Code engines fill code templates from simulator rollouts; \textbf{(c)} Inference speed: Inference time per successful episode of \oursmodel versus $\pi_{0.5}$ and Fast-WAM; \textbf{(d)} Result: Success rates (\%) on \robodojo and \liberopro.}
  \label{fig:teaser}
\end{figure*}

Enabling robots to perceive, reason about, and manipulate 3D environments is a main goal of embodied intelligence.
Current approaches to robotic manipulation follow three paradigms (\ding{182}--\ding{184}), each with its own trade-offs.
\ding{182} \textbf{End-to-End Policies}~\citep{bjorck2025gr00t,black2025pi0,black2024pi0,brohan2023rt,fan2026rethinking,fan2026reswam,ghosh2024octo,guo2026vpp2,kim2025fine,kim2024openvla,kim2026cosmos,miao2026internw0,wang2026patchwam,wang2026openwam,yuan2026fast}, \ie, vision-language-action models (VLAs) and world-action models (WAMs), map camera images and language instructions directly to continuous robot actions, forcing network weights to implicitly memorize camera geometry and robot inverse kinematics (IK); they degrade out of distribution on \liberopro~\citep{zhou2025liberopro}.
\ding{183} \textbf{Frontier-Model Agents}~\citep{chu2026openrua,elmaaroufi2026rho,fu2026capx,hu2026coap,huang2026rax,liang2023code,lu2026aspire,yuan2026openrua,zhang2026roboprobe,zhang2026harnessvla} rely on frontier models (Claude Opus, GPT-6) either at test time inside harnesses ({\eg}, CaP-X~\citep{fu2026capx}, OpenRUA~\citep{chu2026openrua}, uni-robot-agent~\citep{yuan2026openrua}) or across thousands of rollouts to synthesize skill libraries and task-specific scripts ({\eg}, ASPIRE~\citep{lu2026aspire}, RHO~\citep{elmaaroufi2026rho}, RAX~\citep{huang2026rax}, ETM~\citep{hu2026coap}), incurring high API token costs. And many of them outsource 3D perception to external Segment Anything Model 3 (SAM 3)~\citep{carion2025sam3} detectors (\eg, CaP-X) or to the benchmark's 3D object meshes (ETM).
\ding{184} 
\textbf{Compact VLM Agents}~\citep{chen2026showharness,liu2026guava,si2026pyrualean} fine-tune small vision-language models (VLMs) for local deployment. However, they either rely on external SAM 3~\citep{carion2025sam3} detectors for test-time 3D localization, coupled with a grasp planner ({\eg}, Guava-4B~\citep{liu2026guava}, distilled from thousands of GPT-5.4 trajectories) or an auxiliary $\pi_{0.5}$~\citep{black2025pi0} VLA policy ({\eg}, PyRUA-Lean Coder-4B~\citep{si2026pyrualean}), or sacrifice control precision by discretizing actions into directional step tokens ({\eg}, Show-Harness~\citep{chen2026showharness}).

We analyze the aforementioned paradigms \ding{182}--\ding{184} along three dimensions: the agent, its training data, and its inference.

\textbf{Agent.} 
We distinguish agent designs along two aspects: 
how the agent expresses its decisions and how it generalizes 
across tasks.
\textit{Code output}: Outputting executable code rather than continuous actions or step tokens~\citep{black2025pi0,chen2026showharness,kim2024openvla} lets the harness compute 3D geometry analytically, and the control flow and variables of the code carry object states and coordinates across turns. \textit{Task-agnostic control}: At test time, one model per benchmark controls the robot in every task. In contrast, offline program synthesis~\citep{hu2026coap,huang2026rax,lu2026aspire} deploys a separate program for each task and has to search again for every new task.

\textbf{Data.} 
We distinguish training data along two aspects: 
how efficiently they can be generated and what execution 
behaviors they capture.
\textit{No frontier-model rollouts}: Relying on frontier models to produce trajectories, skills, or programs~\citep{chen2026showharness,fu2026capx,hu2026coap,huang2026rax,liu2026guava,lu2026aspire} incurs high API costs and limits scaling to large task suites. \textit{Failure recovery}: Recovery trajectories teach a policy to recover from execution errors, \eg, to detect a missed grasp and re-grasp. A policy trained only on normal demonstrations~\citep{black2025pi0,kim2024openvla} cannot recover.

\textbf{Inference.}
We distinguish inference paradigms along two 
aspects: their dependence on frontier models and their reliance 
on auxiliary components at deployment.
\textit{No frontier-model calls}: Querying frontier models at test time~\citep{chu2026openrua,fu2026capx,yuan2026openrua} adds cost and latency. \textit{No extra modules}: Relying on external detectors such as SAM 3~\citep{carion2025sam3}, grasp planners, auxiliary VLA policies, or object meshes~\citep{fu2026capx,hu2026coap,liu2026guava,si2026pyrualean} requires more GPU memory and engineering at deployment.

As shown in \textbf{Table\,\ref{tab:paradigm}}, none of the prior methods has all six properties, leading to three questions, one per dimension:

\begin{tcolorbox}[before skip=3mm, after skip=3mm, boxsep=0.0cm, middle=0.0cm, top=0.15cm, bottom=0.15cm, boxrule=0.6pt]
\centering
\begin{tabular}{@{}l@{}}
    \textit{\textbf{(Q1) Agent:} How can a small model run a robot like a frontier model, without a detector?}\\[1pt]
    \textit{\textbf{(Q2) Data:} How can robot training data scale up without frontier-model rollouts?}\\[1pt]
    \textit{\textbf{(Q3) Inference:} How can code accelerate robot-use agents to VLA-level efficiency?}
\end{tabular}
\end{tcolorbox}

\begin{wraptable}{r}{0.5\linewidth}
  \vspace{-0.74pt}%
  \centering
  \caption{\footnotesize
  Comparison of representative methods along the three questions: Agent (Q1), Data (Q2), and Inference (Q3). \textit{Frontier-Free}: No frontier-model rollouts (Data) or calls at test time (Inference); \textit{No Extra Module}: No external detector, grasp planner, auxiliary VLA, or object mesh. }
  \label{tab:paradigm}
  \footnotesize
  \setlength{\tabcolsep}{0.9pt}
  \renewcommand{\arraystretch}{0.94}
  \settowidth{\propcolw}{\propheadfont\begin{tabular}{@{}c@{}}Output\\Agnostic\\Frontier-\\Recovery\\No Extra\\Module\end{tabular}}%
  \begin{tabular}{l*{6}{P}}
    \toprule[1pt]
    & \multicolumn{2}{c}{\textbf{Agent}} & \multicolumn{2}{c}{\textbf{Data}} & \multicolumn{2}{c}{\textbf{Inference}} \\
    \cmidrule(lr){2-3} \cmidrule(lr){4-5} \cmidrule(l){6-7}
    \raisebox{9.7pt}[0pt][0pt]{Method} & \prophead{Code\\Output} & \prophead{Task-\\Agnostic} & \prophead{Frontier-\\Free} & \prophead{Failure\\Recovery} & \prophead{Frontier-\\Free} & \prophead{No Extra\\Module} \\
    \midrule
    \rowcolor{vlarow}\multicolumn{7}{l}{\textit{End-to-End Policies}} \\
    \rowcolor{vlarow}\methodcite{OpenVLA}{kim2024openvla} & \xmark & \cmark & \cmark & \xmark & \cmark & \cmark \\
    \rowcolor{vlarow}\methodcite{$\pi_{0.5}$}{black2025pi0} & \xmark & \cmark & \cmark & \xmark & \cmark & \cmark \\
    \rowcolor{vlarow}\methodcite{Fast-WAM}{yuan2026fast} & \xmark & \cmark & \cmark & \xmark & \cmark & \cmark \\
    \rowcolor{vlarow}\methodcite{ResWAM}{fan2026reswam} & \xmark & \cmark & \cmark & \xmark & \cmark & \cmark \\
    \midrule
    \rowcolor{coderow}\multicolumn{7}{l}{\textit{Frontier-Model Agents}} \\
    \rowcolor{coderow}\methodcite{CaP-X}{fu2026capx} & \cmark & \cmark & \xmark & \xmark & \xmark & \xmark \\
    \rowcolor{coderow}\methodcite{ASPIRE}{lu2026aspire} & \cmark & \xmark & \xmark & \cmark & \cmark & \xmark \\
    \rowcolor{coderow}\methodcite{RAX}{huang2026rax} & \cmark & \xmark & \xmark & \cmark & \cmark & \cmark \\
    \rowcolor{coderow}\methodcite{ETM}{hu2026coap} & \cmark & \xmark & \xmark & \cmark & \cmark & \xmark \\
    \midrule
    \rowcolor{agentrow}\multicolumn{7}{l}{\textit{Compact VLM Agents}} \\
    \rowcolor{agentrow}\methodcite{Guava}{liu2026guava} & \xmark & \cmark & \xmark & \cmark & \cmark & \xmark \\
    \rowcolor{agentrow}\methodcite{PyRUA-Lean}{si2026pyrualean} & \cmark & \cmark & \cmark & \xmark & \cmark & \xmark \\
    \rowcolor{agentrow}\methodcite{Show-Harness}{chen2026showharness} & \xmark & \cmark & \xmark & \cmark & \cmark & \cmark \\
    \midrule
    \rowcolor{oursrow}\textbf{\ours (Ours)} & \cmark & \cmark & \cmark & \cmark & \cmark & \cmark \\
    \bottomrule[1pt]
  \end{tabular}
\end{wraptable}

To answer these questions, we propose \textbf{\ours}, a 
robot-use agent (RUA) that leverages code as a unifying 
mechanism across agent design, training data generation, 
and inference. In brief, a 2B VLM ({\oursmodel}) writes 
executable code inside a detector-free harness (\textbf{Q1}), 
code engines generate its training data (\textbf{Q2}), and 
code templates accelerate its decoding (\textbf{Q3}). 
We elaborate on these three code-centric designs below.

More specifically, \textit{first}, to address \textbf{Q1} 
(\textbf{\cref{sec:formulation}}), we represent robot actions as 
executable code. As shown in \textbf{Fig.\,\ref{fig:teaser}(a)}, 
{\oursmodel} operates within a harness that executes the 
generated code.
Requiring neither external detectors such as SAM 3 nor frontier models, the harness uses its \textit{state manager} to process inputs and record state feedback, prompts {\oursmodel} to write a Python cell with the 2D positions $(u, v)$ in the camera image and 3D offsets it predicts, and calls its \textit{3D vision solver} to deproject 2D positions to 3D points and its \textit{motion controller} to move the arm and gripper in a multi-turn loop.
\textit{Second}, to address \textbf{Q2} (\textbf{\cref{sec:method}}), we let code write the training data. As illustrated in Fig.\,\ref{fig:teaser}(b), \textit{code engines}, one per task cluster, write multi-turn trajectories of images and cells from offline simulator rollouts without frontier-model calls. Through \textit{3D-to-2D contact grounding}, a code engine takes the surface point $\bp_s^\star$ (the point on the object's visible surface that depth measures) and the contact point $\bp_c^\star$ (where the gripper fingers close, often inside the object), projects $\bp_s^\star$ into the global or wrist camera to get its 2D position $(u^\star, v^\star)$, and writes the 3D offset $\bdelta^\star = \bp_c^\star - \hat{\bp}_s$ into the cell, where $\hat{\bp}_s$ is the surface point deprojected from $(u^\star, v^\star)$. Through \textit{failure-recovery synthesis}, it injects a perturbation during the grasp so that the grasp misses; the perturbed turn is masked from the loss, and the turns after it, which lift the arm, re-ground the object, and re-grasp it, teach {\oursmodel} to recover.
\textit{Third}, to address \textbf{Q3} (\textbf{\cref{sec:inference}}), we speed up the decoding of code. A smaller vocabulary and 8-bit weights make each forward pass cheaper, and, since code is predictable, speculative decoding through code templates checks many drafted tokens in one forward pass, cutting the time per turn from 1.17\,s to 0.22\,s on one RTX A6000 while \liberopro success stays between $58.3\%$ and $58.6\%$; as shown in Fig.\,\ref{fig:teaser}(c), a successful episode then needs only $0.6$\,s of model time, less than end-to-end policies such as $\pi_{0.5}$ and Fast-WAM.
\textit{Fourth}, in \textbf{\cref{sec:experiments}} and Fig.\,\ref{fig:teaser}(d), we show the performance of {\oursmodel} on \libero, \liberopro, \robodojo, and a real robot.
Our main contributions are:

\noindent \ding{182} \textbf{Agent-wise}, we make code the action: We build a robot-use agent in which {\oursmodel} points at 2D positions and writes Python cells inside a harness with no SAM 3 detectors, auxiliary VLA policies, 3D object meshes, or frontier models at test time.

\noindent \ding{183} \textbf{Data-wise}, we let code write the training data: Per-cluster \textit{code engines} turn offline simulator rollouts into multi-turn supervised fine-tuning (SFT) data without frontier-model calls, so scaling the data up only takes more simulator rollouts.

\noindent \ding{184} \textbf{Inference-wise}, we speed up the code generation of {\oursmodel} with a smaller vocabulary, 8-bit weights, and speculative decoding through code templates, reducing the time per turn from $1.17$\,s to $0.22$\,s ($5.4\times$) on one RTX A6000 with almost no change in \liberopro success; a successful episode then takes $0.6$\,s of model time, less than the $2.1$--$4.1$\,s of $\pi_{0.5}$, OpenVLA-OFT, and Fast-WAM on the same GPU.

\noindent \ding{185} \textbf{Experiment-wise}, across 82 tasks on \libero~\citep{liu2023libero}, \liberopro~\citep{zhou2025liberopro}, and bimanual \robodojo~\citep{chen2026robodojo}, {\oursmodel} reaches $90.2\%$ on \libero, $58.7\%$ on \liberopro (above all compared end-to-end policies), and $30.1\%$ on \robodojo. On a real Franka arm, it succeeds in $84.4\%$ of trials over three tasks.

\section{Related Work}
\label{sec:related}

\paragraph{End-to-end policies (VLAs/WAMs).}
End-to-end policies adapt pretrained vision-language or video backbones to map visual observations and instructions directly to robot actions. Early methods such as RT-2~\citep{brohan2023rt}, Octo~\citep{ghosh2024octo}, and OpenVLA~\citep{kim2024openvla} discretize or diffuse end-effector actions, while OpenVLA-OFT~\citep{kim2025fine}, $\pi_0$~\citep{black2024pi0}, $\pi_{0.5}$~\citep{black2025pi0}, GR00T N1~\citep{bjorck2025gr00t}, and Simate-beta~\citep{simate2026} adopt parallel regression or flow-matching heads for continuous control. WAMs such as Fast-WAM~\citep{yuan2026fast}, Cosmos Policy~\citep{kim2026cosmos}, OpenWAM~\citep{wang2026openwam}, InternW0-$\Delta$~\citep{miao2026internw0}, PatchWAM~\citep{wang2026patchwam}, ResWAM~\citep{fan2026reswam}, Awomo-0.5~\citep{awomo2026}, and VPP2~\citep{guo2026vpp2} further couple action generation with latent world prediction, and ENPIRE~\citep{xiao2026enpire} and EmbodiedSWE~\citep{shen2026embodiedswe} synthesize training demonstrations from coding agents. Despite high in-distribution success on standard benchmarks~\citep{chen2025robotwin,liu2023libero}, end-to-end policies entangle 3D camera geometry and IK inside their weights, and they degrade under spatial perturbations on \liberopro~\citep{zhou2025liberopro} and on the sub-centimeter bimanual tasks of \robodojo~\citep{chen2026robodojo}. As \cref{tab:paradigm} shows, none of them outputs code or recovers from failures. In contrast, {\ours} delegates 3D geometry and kinematics to a harness and trains {\oursmodel} to point at 2D positions and write code.

\paragraph{Frontier-model agents.}
Early programmatic approaches such as Code as Policies~\citep{liang2023code}, ProgPrompt~\citep{singh2023progprompt}, VoxPoser~\citep{huang2023voxposer}, and ReKep~\citep{huang2024rekep} prompt LLMs to compose control primitives or keypoint constraints with external detectors. Recent agentic harnesses close the perception-action loop across turns: CaP-X~\citep{fu2026capx}, Harness VLA~\citep{zhang2026harnessvla}, PhysicalRSI~\citep{physicalrsi2026}, OpenRUA~\citep{chu2026openrua}, RoboProbe~\citep{zhang2026roboprobe}, and uni-robot-agent~\citep{yuan2026openrua} pair frontier or large open-weight models with segmentation tools, skill libraries, ROS\,2 interfaces, or frozen VLA primitives, yet suffer from high token use and imprecise zero-shot pointing~\citep{yuan2026openrua,fan2026cyclicreflex}. Meanwhile, offline program-synthesis systems including ASPIRE~\citep{lu2026aspire}, RHO~\citep{elmaaroufi2026rho}, RAX~\citep{huang2026rax}, and ETM~\citep{hu2026coap} run frontier-model coding agents in online exploration or self-improvement loops to write task-specific Python scripts and 3D mesh-matching libraries. These methods show the value of explicit state and backtracking, but they incur high API costs, write a separate program for each task, in some cases rely on the benchmark's object meshes~\citep{hu2026coap}, and train no model shared across tasks.

\paragraph{Compact VLM agents.}
For local deployment without frontier models, recent works fine-tune small VLMs inside agent harnesses. Guava~\citep{liu2026guava} distills online GPT-5.4 rollouts into Guava-4B, and PyRUA-Lean~\citep{si2026pyrualean} trains Coder-4B by reinforcement learning~\citep{schulman2017proximal,yu2025dapo,fan2026up} on its own rollouts; however, both still depend at test time on external SAM 3~\citep{carion2025sam3} detectors, paired with a grasp planner in Guava and with an auxiliary $\pi_{0.5}$ VLA policy in PyRUA-Lean, and Guava also needs many frontier-model rollouts to collect data. Show-Harness~\citep{chen2026showharness} instead avoids external detectors by outputting directional step tokens, which gives up analytic 3D geometry and program branching. {\ours} teaches {\oursmodel} 3D-to-2D contact grounding and failure recovery with data written by code engines, without frontier-model calls.

\section{How Can a Small Model Run a Robot Like a Frontier Model, Without a Detector?}
\label{sec:hicode}\label{sec:formulation}

To address Q1, we detail the design of the harness (\textbf{\cref{sec:harness}}) and {\oursmodel} (\textbf{\cref{sec:inner_vlm}}).
As illustrated in \cref{fig:teaser}(a), the key design principle of {\ours} is to decouple visual reasoning from 3D geometry and low-level control through multi-turn code generation and execution.
We design a harness with three modules for this decoupling: The \textit{state manager}, the \textit{3D vision solver}, and the \textit{motion controller}.
Given a task instruction $\mathcal{T}$, {\ours} operates in a closed loop over turns $t = 0, 1, 2, \dots$.
At each turn, the \textit{state manager} processes observations and state feedback to prompt {\oursmodel}, which predicts 2D positions and 3D offsets and generates a Python cell $\tilde{c}_t$.
Unless the task is complete, the harness executes $\tilde{c}_t$, invoking the \textit{3D vision solver} to deproject 2D positions into 3D points and the \textit{motion controller} to control the robot arm and gripper, before returning updated state feedback for the next turn.
The entire process requires neither external detectors nor frontier models.

\subsection{Detector-free harness}
\label{sec:harness}

Unlike agent harnesses that bundle external detectors (\eg, SAM 3~\citep{carion2025sam3}), grasp planners~\citep{liu2026guava}, auxiliary VLAs~\citep{si2026pyrualean}, or 3D object meshes~\citep{hu2026coap}, our harness is small: It has 9 primitives (about 230 lines of Python) in three modules (\textit{state manager}, \textit{3D vision solver}, and \textit{motion controller} in \textbf{Table\,\ref{tab:robo_api}}), uses only deterministic math, and keeps the same primitives for all 82 tasks:

\begin{table*}[!htbp]
  \centering
  \caption{\footnotesize
  The 9 primitives of the \ours harness in three modules (\textit{state manager}, \textit{3D vision solver}, and \textit{motion controller}), with the input, output, and operation of each.}
  \label{tab:robo_api}
  \footnotesize
  \setlength{\tabcolsep}{5.5pt}
  \renewcommand{\arraystretch}{0.96}
  \resizebox{\textwidth}{!}{%
  \begin{tabular}{l|l|l|l}
    \toprule[1pt]
    \textbf{Primitive} & \textbf{Input} & \textbf{Output} & \multicolumn{1}{c}{\textbf{Operation}} \\
    \midrule
    \rowcolor{syninput}\multicolumn{4}{l}{\textit{\textbf{1.\ State manager}}} \\
    \rowcolor{syninput}\texttt{robo.tcp\_state} & Arm ID & $\bp_{\mathrm{tcp}} \in \mathbb{R}^3$ & Return the 3D position of the tool center point (TCP). \\
    \rowcolor{syninput}\texttt{robo.gripper\_state} & Arm ID & $(w_{\mathrm{grip}},\, b_{\mathrm{hold}})$ & Return the gripper width $w_{\mathrm{grip}}$ and holding flag $b_{\mathrm{hold}}$. \\
    \midrule
    \rowcolor{synpixel}\multicolumn{4}{l}{\textit{\textbf{2.\ 3D vision solver}}} \\
    \rowcolor{synpixel}\texttt{robo.observe} & Camera ID & $(I_t,\, D_t)$ & Capture an RGB frame $I_t \in \mathcal{I}_t$ and depth map $D_t$. \\
    \rowcolor{synpixel}\texttt{robo.depth\_at} & Camera ID, $(u, v)$ & $d \in \mathbb{R}_+$ & Return the depth $d$ at 2D position $(u, v)$. \\
    \rowcolor{synpixel}\texttt{robo.deproject} & Camera ID, $(u, v, d)$ & $\bp_s \in \mathbb{R}^3$ & Deproject $(u, v, d)$ to the surface point $\bp_s$ via $\bK^{-1}$ and $\bT_{\mathrm{world}\leftarrow\mathrm{cam}}(\bq_t)$. \\
    \midrule
    \rowcolor{synoffset}\multicolumn{4}{l}{\textit{\textbf{3.\ Motion controller}}} \\
    \rowcolor{synoffset}\texttt{robo.move\_ee} & 3D position $\tilde{\bp}_c \in \mathbb{R}^3$ & State $s_t$ & Move the TCP to $\tilde{\bp}_c$ by IK. \\
    \rowcolor{synoffset}\texttt{robo.move\_delta} & $[\Delta x, \Delta y, \Delta z]^\top$ & State $s_t$ & Move the TCP by a relative Cartesian displacement. \\
    \rowcolor{synoffset}\texttt{robo.set\_gripper} & Close flag & State $s_t$ & Close or open the gripper. \\
    \rowcolor{synoffset}\texttt{robo.reset\_arm} / \texttt{done} & Arm ID / None & $s_t$ / $b_{\mathrm{done}}$ & Move arm(s) to a home pose clear of the cameras, or end the episode. \\
    \bottomrule[1pt]
  \end{tabular}%
  }
\end{table*}

\paragraph{State manager.}
To track execution status and format multi-turn inputs (\cref{tab:robo_api}, Group~1), the \textit{state manager} provides two primitives: \texttt{robo.tcp\_state}, which returns the active arm and the 3D position $\bp_{\mathrm{tcp}} \in \mathbb{R}^3$ of its TCP (tool center point) in the world frame; and \texttt{robo.gripper\_state}, which returns the gripper width $w_{\mathrm{grip}} \in \mathbb{R}$ and a holding flag $b_{\mathrm{hold}} = \mathbb{I}[w_{\mathrm{grip}} > w_{\min}]$ under closure commands, which tells whether an object is grasped. Together with termination status $b_{\mathrm{done}}$, these outputs form the state feedback $s_t = (\bp_{\mathrm{tcp}},\, w_{\mathrm{grip}},\, b_{\mathrm{hold}},\, b_{\mathrm{done}})$. In addition, the \textit{state manager} keeps the code history $c_{0:t-1}$ and the Python variables it defines across turns, so variables defined earlier (\eg, the container position \texttt{dst\_0} or the object position \texttt{pos\_0} saved before occlusion) remain available later, which gives the agent memory across turns.

\paragraph{3D vision solver.}
To turn 2D positions into 3D surface points (\cref{tab:robo_api}, Group~2), the \textit{3D vision solver} provides three primitives: \texttt{robo.observe}, \texttt{robo.depth\_at}, and \texttt{robo.deproject}. \texttt{robo.observe} captures the RGB frames $\mathcal{I}_t = \{I_t^{\mathrm{global}}, I_t^{\mathrm{wrist}}\}$ and depth maps $D_t$ from the global and wrist cameras. \texttt{robo.depth\_at} returns the depth $d \in \mathbb{R}_+$ at a 2D position $(u, v)$. Near a thin object boundary (\eg, a test-tube rim), a $1$--$2$ pixel error can make the camera ray slip off the edge onto the table; to avoid this, \texttt{robo.depth\_at} inspects a $9\times 9$ window around $(u, v)$ on $D_t$, discarding readings outside the camera's valid range: When the window straddles an object boundary (the spread between the 20th and 80th depth percentiles exceeds $1.5$\,cm), it returns the closer foreground depth (the 20th percentile) rather than the background depth; otherwise it returns the window median. Given a 2D position $(u, v)$ and depth $d$, \texttt{robo.deproject} maps $(u, v, d)$ to the surface point $\bp_s = [x_s,\, y_s,\, z_s]^\top \in \mathbb{R}^3$ in the world frame by pinhole deprojection, with the camera pose given by forward kinematics (FK) at the current joint angles (\textbf{Eq.\,\eqref{eq:deproject}}):
\begin{equation}
  \bp_s = \Big(\bT_{\mathrm{world}\leftarrow\mathrm{cam}}(\bq_t)\,\widetilde{\bK}^{-1} \big[u d,\, v d,\, d,\, 1\big]^\top\Big)_{1:3},
  \label{eq:deproject}%
\end{equation}%
where $\widetilde{\bK}^{-1} = \mathrm{diag}(\bK^{-1}, 1) \in \mathbb{R}^{4\times 4}$ embeds the $3\times 3$ intrinsic inverse $\bK^{-1}$ and $\bT_{\mathrm{world}\leftarrow\mathrm{cam}}(\bq_t) \in \mathrm{SE}(3)$ is the camera-to-world extrinsic transform computed from the current joint angles $\bq_t$ (derivations in \textbf{\cref{app:matrix_math}}).

\paragraph{Motion controller.}
To move the robot (\cref{tab:robo_api}, Group~3), the \textit{motion controller} provides four primitives. First, \texttt{robo.move\_ee} moves the TCP to a 3D position $\tilde{\bp}_c \in \mathbb{R}^3$, with an optional grasp yaw that cells compute from two 2D positions, by solving IK for the joint angles $\bq^\star$ within the joint limits $[\bq_{\min},\, \bq_{\max}]$ (\textbf{Eq.\,\eqref{eq:dls_ik}}):
\begin{equation}
  \bq^\star = \arg\min_{\bq \in [\bq_{\min},\, \bq_{\max}]} \big\|\mathrm{FK}(\bq) - \tilde{\bp}_c\big\|_2^2,
  \label{eq:dls_ik}%
\end{equation}%
where $\mathrm{FK}(\bq) \in \mathbb{R}^3$ is the TCP position given by FK; in bimanual \robodojo, targets go to the left ($x \le 0$) or right ($x > 0$) arm unless the cell names the arm. Second, \texttt{robo.move\_delta} applies a relative Cartesian displacement $\bp_{\mathrm{tcp}} \leftarrow \bp_{\mathrm{tcp}} + [\Delta x, \Delta y, \Delta z]^\top \in \mathbb{R}^3$ (\eg, lifting after a grasp). Third, \texttt{robo.set\_gripper} closes or opens the gripper. Finally, \texttt{robo.reset\_arm} / \texttt{robo.done} returns the arm(s) to a home pose that leaves the cameras unblocked or signals the end of the episode ($b_{\mathrm{done}}=\mathrm{True}$).

\subsection{VLM as a code policy}
\label{sec:inner_vlm}

At each turn $t$, given the current multi-view RGB frames $\mathcal{I}_t$, state feedback history $s_{1:t}$, code history $c_{0:t-1}$, and task instruction $\mathcal{T}$ (\textbf{Table\,\ref{tab:synthesis_vs_inference}}, left), {\oursmodel} generates a Python cell $\tilde{c}_t \sim \pi_{\bTheta}(\mathcal{I}_t,\, s_{1:t},\, c_{0:t-1},\, \mathcal{T})$ that names 2D positions and 3D offsets and calls harness primitives to carry out the next step or end the episode, using five capabilities:

\begin{table*}[!htbp]
  \centering
  \caption{\footnotesize
  The input, 2D and 3D variables, and output of \ours at turn~$t$, computed at evaluation and in training data synthesis. Here $\tilde{\cdot}$ denotes predicted values, $\star$ denotes ground-truth values, and $\hat{\bp}_s$ is the surface point deprojected from $(u^\star, v^\star)$.}
  \label{tab:synthesis_vs_inference}
  \footnotesize
  \setlength{\tabcolsep}{9.0pt}
  \renewcommand{\arraystretch}{0.96}
  \resizebox{\textwidth}{!}{%
  \begin{tabular}{l|l|l}
    \toprule[1pt]
    & \multicolumn{1}{c|}{\textbf{Evaluation}} & \multicolumn{1}{c}{\textbf{Training Data Synthesis}} \\
    \midrule
    \rowcolor{syninput}\textbf{Input} &
    \twolinel{Current multi-view RGB $\mathcal{I}_t$, depth $D_t$,}{state $s_{1:t}$, code history $c_{0:t-1}$, task $\mathcal{T}$} &
    \twolinel{Ground-truth 3D points $\bp_s^\star, \bp_c^\star$,}{depth map $D_t$, joint angles $\bq_t$} \\
    \midrule
    \rowcolor{synpixel}\textbf{1.\ 2D position $(u, v)$} &
    \twolinel{Predicted by \oursmodel from $\mathcal{I}_t$:}{$(\tilde{u}, \tilde{v}) \in \tilde{c}_t \sim \pi_{\bTheta}\big(\mathcal{I}_t,\, s_{1:t},\, c_{0:t-1},\, \mathcal{T}\big)$} &
    \twolinel{Forward camera projection of $\bp_s^\star$:}{$(u^\star, v^\star) = \big\lfloor \Pi\big(\bK,\, \bT_{\mathrm{cam}\leftarrow\mathrm{world}}(\bq_t)\,\bp_s^\star\big) \big\rceil$} \\
    \midrule
    \rowcolor{syndepth}\textbf{2.\ Depth $d$ \& surface $\bp_s$} &
    \twolinel{Depth query \& deprojection:}{$\tilde{d} = \texttt{depth\_at}(\tilde{u}, \tilde{v}), \;\; \tilde{\bp}_s = \texttt{deproject}(\tilde{u}, \tilde{v}, \tilde{d})$} &
    \twolinel{Query depth $D_t$ \& deproject at $(u^\star, v^\star)$:}{$d^\star = \texttt{depth\_at}(u^\star, v^\star), \;\; \hat{\bp}_s = \texttt{deproject}(u^\star, v^\star, d^\star)$} \\
    \midrule
    \rowcolor{synoffset}\textbf{3.\ 3D offset $\bdelta$} &
    \twolinel{Predicted by \oursmodel in $\tilde{c}_t$:}{$\tilde{\bdelta} = [\tilde{\delta}_x, \tilde{\delta}_y, \tilde{\delta}_z]^\top \in \tilde{c}_t \sim \pi_{\bTheta}\big(\mathcal{I}_t,\, s_{1:t},\, c_{0:t-1},\, \mathcal{T}\big)$} &
    \twolinel{Subtract surface point from contact point:}{$\bdelta^\star = \bp_c^\star - \hat{\bp}_s$} \\
    \midrule
    \rowcolor{synoutput}\textbf{Output} &
    \twolinel{Execute $\tilde{c}_t$ to get the contact point $[x, y, z]$:}{$\tilde{\bp}_c = [x, y, z]^\top = \tilde{\bp}_s + \tilde{\bdelta} \xrightarrow{\mathrm{IK}} \texttt{robo.move\_ee}$} &
    \twolinel{Write the ground-truth cell:}{$c_t^\star = \mathrm{Template}\big(u^\star, v^\star, \bdelta^\star\big)$} \\
    \bottomrule[1pt]
  \end{tabular}%
  }
\end{table*}

\paragraph{Visual reasoning and grounding.}
From the RGB frames $\mathcal{I}_t$ and instruction $\mathcal{T}$, {\oursmodel} identifies target objects, orderings (\eg, sorting nesting dolls by size or uncovering blocks in memorized color order), and receptacles (\eg, test-tube rack slots) without external detectors or 3D object meshes. It grounds each target by writing its 2D position $(\tilde{u}, \tilde{v})$ into $\tilde{c}_t$. The cell reads the depth $\tilde{d}$ at that 2D position with \texttt{robo.depth\_at} and computes the surface point $\tilde{\bp}_s$ with \texttt{robo.deproject} (\cref{eq:deproject}), so the 3D position comes from the camera's depth, not from the model.

\begin{figure*}[!htbp]
  \centering
  \includegraphics[width=\textwidth]{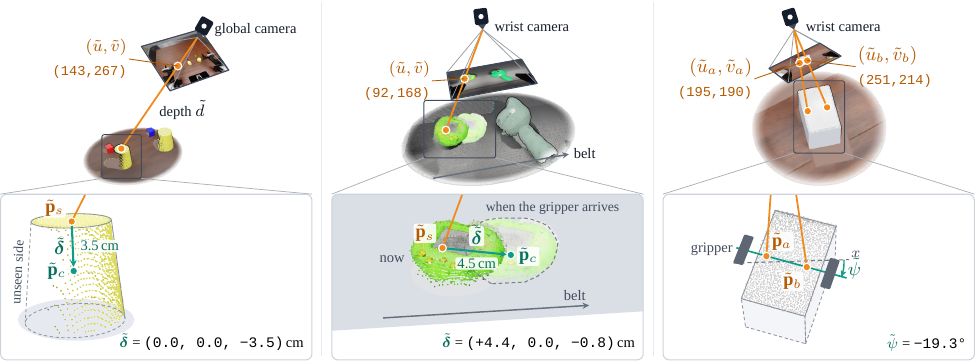}\\[2pt]
  {\footnotesize\makebox[0.320513\textwidth][c]{\textbf{(a)} 3D offset to a hidden contact point}\makebox[0.358974\textwidth][c]{\textbf{(b)} 3D offset to where the object will be}\makebox[0.320513\textwidth][c]{\textbf{(c)} Object yaw from two points}}
  \caption{\footnotesize
  Examples of 3D offset and object yaw. (a) For a cup, the contact point $\tilde{\bp}_c$ is inside it, below the surface point $\tilde{\bp}_s$ on its visible top. (b) For a toy on a moving belt, $\tilde{\bp}_c$ is ahead of $\tilde{\bp}_s$, where the toy will be when the gripper arrives. (c) For a block, the yaw comes from two 2D positions on its top.}
  \label{fig:grounding_3d}
\end{figure*}

\paragraph{3D offset prediction.}
Deprojection gives the surface point $\tilde{\bp}_s$ that the camera sees, not the contact point $\tilde{\bp}_c$ where the gripper should go. To close this gap (\cref{tab:synthesis_vs_inference}, left), {\oursmodel} predicts the 3D offset $\tilde{\bdelta} = [\tilde{\delta}_x, \tilde{\delta}_y, \tilde{\delta}_z]^\top$ inside $\tilde{c}_t$ and adds it to $\tilde{\bp}_s$ to get the contact point $\tilde{\bp}_c = [x, y, z]^\top = \tilde{\bp}_s + \tilde{\bdelta}$, which it passes to \texttt{robo.move\_ee}. Two examples in \textbf{Fig.\,\ref{fig:grounding_3d}} show why the offset matters. In \cref{fig:grounding_3d}(a), $\tilde{\bp}_s$ is a point on the visible top of a cup, and the contact point $\tilde{\bp}_c$ is $3.5$\,cm below it, inside the cup ($\tilde{\bdelta} = (0.0, 0.0, -3.5)$\,cm). In \cref{fig:grounding_3d}(b), $\tilde{\bp}_s$ is a point on a toy on a moving belt, where the wrist camera sees it now, and $\tilde{\bp}_c$ is the contact point on the toy when the gripper arrives, $4.4$\,cm further along the belt and $0.8$\,cm lower ($\tilde{\bdelta} = (+4.4, 0.0, -0.8)$\,cm).

\paragraph{Object yaw from two points.}
One point fixes where an object is, but not which way it lies. When the grasp has to match the object's orientation, {\oursmodel} points at two 2D positions on the object, $(\tilde{u}_a, \tilde{v}_a)$ and $(\tilde{u}_b, \tilde{v}_b)$, which the \textit{3D vision solver} deprojects into $\tilde{\bp}_a$ and $\tilde{\bp}_b$. The cell then computes the yaw of the line through them, $\tilde{\psi} = \operatorname{atan2}(\tilde{y}_b - \tilde{y}_a,\, \tilde{x}_b - \tilde{x}_a)$, wrapped to $[-\pi/2, \pi/2)$ because a parallel gripper looks the same after a half turn, and passes the gripper yaw $\tilde{\psi} - \pi/2$ to \texttt{robo.move\_ee(..., yaw=...)}, so the gripper turns to match the object before it closes. In \cref{fig:grounding_3d}(c), the wrist-camera 2D positions $(195, 190)$ and $(251, 214)$ land $2.5$\,cm apart on the top of a block and give $\tilde{\psi} = -19.3^\circ$, while the block itself is turned by $-19.1^\circ$.

\begin{figure*}[!htbp]
  \centering
  \includegraphics[width=\textwidth]{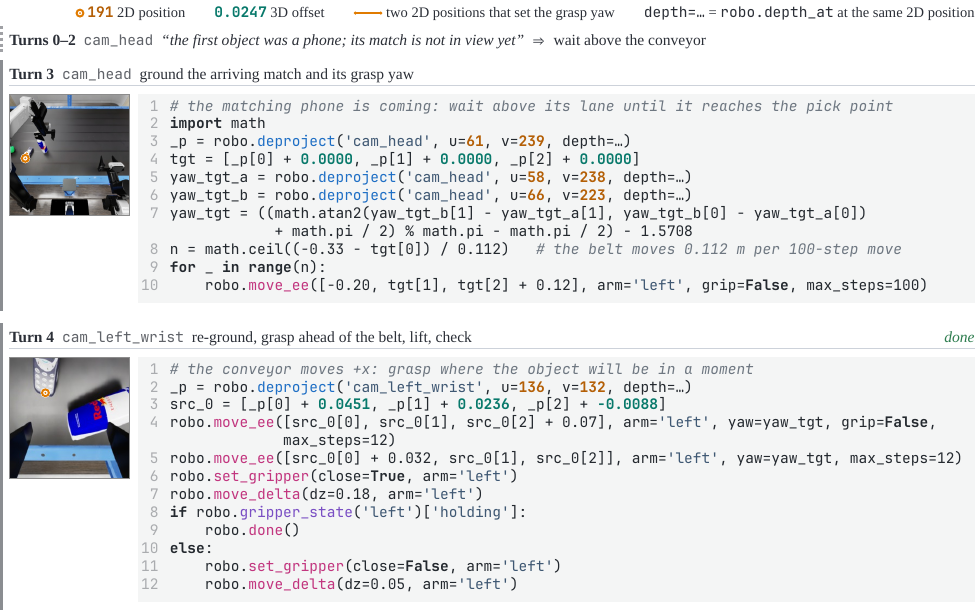}
  \caption{\footnotesize
  Example of {\oursmodel} on the \robodojo task ``Remember the first object on the conveyor, then pick the matching object when it appears again.''}
  \label{fig:example_conveyor}
\end{figure*}

\paragraph{Camera switching.}
{\oursmodel} also switches cameras across turns if needed. In the conveyor task of \textbf{Fig.\,\ref{fig:example_conveyor}}, Turn~3 grounds the arriving phone in the global camera and waits above its lane; Turn~4 switches to the left wrist camera to avoid the parallax of the global camera, re-grounds the phone at $(\tilde{u}, \tilde{v}) = (136, 132)$, and adds $\tilde{\bdelta} = [+0.0451, +0.0236, -0.0088]^\top$\,m to form \texttt{src\_0}; it then hovers $7$\,cm above it, descends $3.2$\,cm ahead of it along the belt, closes the gripper (\texttt{robo.set\_gripper(close=True)}), lifts by $18$\,cm (\texttt{dz=0.18}), and calls \texttt{robo.done()} only if the object is held.

\paragraph{State verification and failure recovery.}
Beyond predicting coordinates, {\oursmodel} writes conditional control flow and state checks to handle execution errors. On multi-stage pick-and-place tasks (\textbf{App.\,\ref{app:traj_examples}}), it writes holding checks on $b_{\mathrm{hold}}$ (\texttt{if robo.gripper\_state()[\textquotesingle{}holding\textquotesingle{}]:}) after \texttt{robo.set\_gripper(close=True)}, proceeding to placement only when the object is held. Across turns, {\oursmodel} reads the updated state feedback $s_t$ and RGB frames $\mathcal{I}_t$: If a grasp missed ($b_{\mathrm{hold}}=\mathrm{False}$), for example because the object slipped, {\oursmodel} re-grounds the object on the next turn and re-grasps it.

\section{How Can Robot Training Data Scale Up Without Frontier-Model Rollouts?}
\label{sec:method}

To address Q2, we detail task clustering and code engines (\textbf{\cref{sec:clustering}}), 3D-to-2D contact grounding (\textbf{\cref{sec:grounding}}), and failure-recovery synthesis (\textbf{\cref{sec:recovery}}).
As illustrated in \cref{fig:teaser}(b) and \cref{tab:synthesis_vs_inference} (right), the key design principle of {\ours} is to let code, rather than frontier models, write the training data.
Given offline simulator rollouts, a \textit{code engine}, a Python program shared by the tasks of a cluster, fills its code template with 2D positions and 3D offsets computed from simulator states and writes multi-turn trajectories of images and cells.
Scaling up the data then only takes more simulator rollouts, without frontier-model rollouts.

\subsection{Task clustering and code engines}
\label{sec:clustering}

\paragraph{Task clustering.}
Rather than writing a separate script or running frontier-model exploration for every task, we observe that tasks across \libero and \robodojo share a few kinds of interaction, \eg, reaching and lifting objects, hanging items onto fixtures, stacking by size, packing objects into containers, operating drawers and knobs, and sweeping. In Stage~1 (\cref{fig:teaser}(b), left), we group the $n$ benchmark tasks into $K$ clusters ($K \ll n$) by kind of interaction, so one code template covers all tasks of a cluster, which differ only in target objects, orientations, and receptacles.

\begin{figure}[!htbp]
  \centering
  \includegraphics[width=\linewidth]{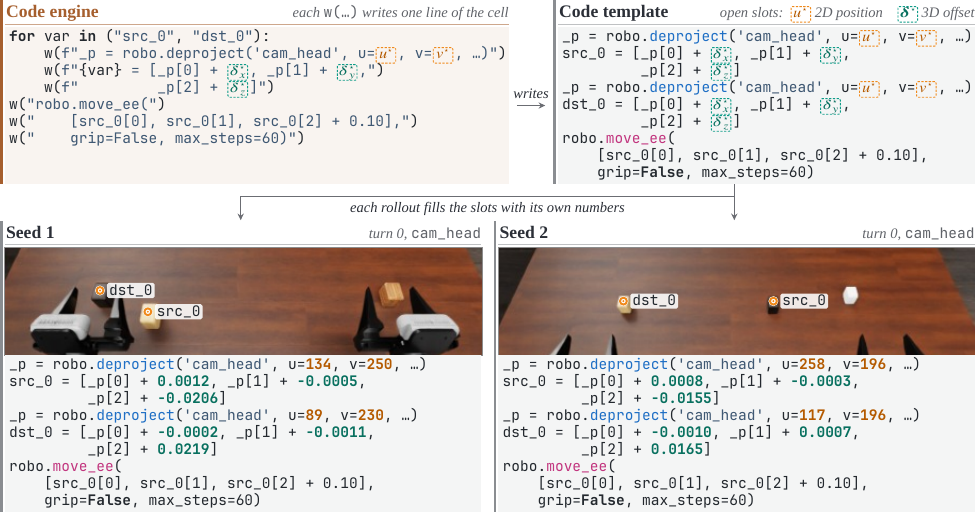}
  \caption{A code engine writes training cells (\robodojo, Turn~0 of ``Stack the three blocks with different textures''): It writes the code template with open slots for 2D positions and 3D offsets (top), and each simulator rollout fills the slots with its own values (bottom).}
  \label{fig:engine_template}
\end{figure}

\paragraph{Code engine construction.}
For each cluster $k \in \{1, \dots, K\}$, we write one code engine (\textit{Engine}~$k$), a Python program that writes the cells of every task in the cluster. \textbf{Fig.\,\ref{fig:engine_template}} shows the code engine of the pick-and-place cluster on a \robodojo stacking task: It holds one code template with the 2D positions and 3D offsets left open, and each simulator rollout fills them with values from its own scene. For each rollout, the code engine (1) reads the ground-truth poses and sizes of the blocks from the simulator and computes the surface point $\bp_s^\star$ and the contact point $\bp_c^\star$ of the block to move and of the block it goes on; (2) converts each pair of points into a 2D position $(u^\star, v^\star)$ and a 3D offset $\bdelta^\star$ (\cref{sec:grounding}); (3) fills the code template with these values to write the cell; and (4) runs the cell in the simulator to record the RGB frames $\mathcal{I}_t$ and state feedback $s_t$. Only rollouts that pass the simulator's success check are kept, and no frontier model is called, so the data grow without API costs. \textbf{Fig.\,\ref{fig:engine_example}} (\textbf{\cref{app:engine}}) shows the code engine of \cref{fig:engine_template}.

\subsection{3D-to-2D contact grounding}
\label{sec:grounding}

\paragraph{3D-to-2D projection and offset computation.}
Each ground-truth cell $c_t^\star$ needs two quantities in its template (\cref{tab:synthesis_vs_inference}, right): (i) the target object's 2D position $(u^\star, v^\star)$ and (ii) the 3D offset $\bdelta^\star$.
At turn~$t$ in the simulator, we know the camera intrinsics $\bK \in \mathbb{R}^{3\times 3}$, the extrinsic transform $\bT_{\mathrm{cam}\leftarrow\mathrm{world}}(\bq_t) \in \mathrm{SE}(3)$ from FK, the depth map $D_t$, and the ground-truth surface point $\bp_s^\star \in \mathbb{R}^3$ and contact point $\bp_c^\star \in \mathbb{R}^3$ of the object in the world frame. From these, we derive both quantities:
\ding{182} \textit{2D position $(u^\star, v^\star)$}: We project the surface point $\bp_s^\star$ into the image via the pinhole camera model (\textbf{Eq.\,\eqref{eq:project_2d}}):
\begin{equation}
  (u^\star, v^\star) = \left\lfloor \Pi\big(\bK,\, \bT_{\mathrm{cam}\leftarrow\mathrm{world}}(\bq_t)\,\bp_s^\star\big) \right\rceil,
  \label{eq:project_2d}%
\end{equation}%
with round-trip deprojection $\hat{\bp}_s = \texttt{deproject}(u^\star, v^\star, \texttt{depth\_at}(u^\star, v^\star))$ (\cref{eq:deproject}) verifying visibility: A camera is used only if the 2D position lies inside the image margin and $\hat{\bp}_s$ lands within a camera-specific tolerance of $\bp_s^\star$; otherwise the code engine tries the next camera in its list.
\ding{183} \textit{3D offset $\bdelta^\star$}: Using the depth $d^\star = \texttt{depth\_at}(u^\star, v^\star)$ on $D_t$, we deproject the 2D position and compute the 3D offset from the deprojected surface point $\hat{\bp}_s$ to the contact point $\bp_c^\star$ (\textbf{Eq.\,\eqref{eq:gt_offset}}):
\begin{equation}
  \hat{\bp}_s = \texttt{deproject}\big(u^\star,\, v^\star,\, d^\star\big), \quad \bdelta^\star = \bp_c^\star - \hat{\bp}_s.
  \label{eq:gt_offset}%
\end{equation}%
As shown in \cref{fig:engine_example} (and \cref{fig:teaser}(b)), substituting the computed $(u^\star, v^\star)$ into the \texttt{u=}, \texttt{v=} arguments of \texttt{robo.deproject} and $\bdelta^\star$ into the offset terms (\texttt{\_p[i] + $\delta_i$}) of the code template gives the ground-truth cell $c_t^\star = \mathrm{Template}(u^\star, v^\star, \bdelta^\star)$.

\subsection{Failure-recovery synthesis}
\label{sec:recovery}

Training only on trajectories where every grasp succeeds leaves the model unable to recover: If a small error in the 2D position makes the fingers miss an object ($b_{\mathrm{hold}}=\mathrm{False}$), the model goes on to placement with an empty gripper. To teach {\oursmodel} to recover, the code engines also write recovery trajectories. \textbf{Fig.\,\ref{fig:recovery_example}} and App.\,\ref{app:traj_examples} show an example.

\paragraph{Missed-grasp injection.}
To make a grasp miss, we change how its cell is executed, not the cell itself. When the first grasp cell of a recovery trajectory closes the gripper, the \textit{motion controller} instead lifts the gripper $3$\,cm, shifts it horizontally by $\bm{\epsilon} = [\epsilon_x, \epsilon_y, 0]^\top$, lowers it again, and then closes it. The shift has length $\|\bm{\epsilon}\|_2 \sim \mathcal{U}(3.5, 5.5)\,\mathrm{cm}$ and points across the gripper's closing axis ($\pm 30^\circ$), so the fingers close beside the object ($b_{\mathrm{hold}} = \mathrm{False}$).

\paragraph{Retreat and re-grounding.}
Right after the lift, every grasp cell checks the holding flag $b_{\mathrm{hold}}$ returned by \texttt{robo.gripper\_state}. After a miss, the cell opens the gripper and moves it up so that it does not block the wrist camera's view of the object in the next image (\eg, \texttt{robo.move\_delta(dz=0.05)}). Since the object may have moved (\eg, on a conveyor belt), the next cells do not reuse the old target: The code engine grounds the object again in the new images (\cref{eq:project_2d,eq:gt_offset}) and writes the cells of a new grasp.

\section{\texorpdfstring{How Can Code Accelerate Robot-Use Agents to VLA-Level Efficiency?}{How Can Code Accelerate Robot-Use Agents to VLA-Level Efficiency?}}
\label{sec:inference}

To address Q3, we speed up the code generation of {\oursmodel} with three changes: A smaller vocabulary, 8-bit weights, and speculative decoding through code templates (\textbf{Table\,\ref{tab:speed}}).
The key design principle is to exploit the predictability of code, so that one forward pass can check many drafted tokens instead of writing a single one.

\begin{table}[!htbp]
  \centering
  \caption{
  Inference speed-up methods: Time per turn replayed on one RTX A6000 at batch size $1$, and \liberopro success rate over all four suites (SR,~\%). All settings decode greedily with vLLM~\citep{kwon2023vllm}.}
  \label{tab:speed}
  \footnotesize
  \setlength{\tabcolsep}{3.6pt}
  \renewcommand{\arraystretch}{0.96}
  \adjustbox{max width=\linewidth}{%
  \begin{tabular}{l|cc|c}
    \toprule[1pt]
    Setting & Time per turn (s) & Speedup & \liberopro SR \\
    \midrule
    16-bit weights & 1.17 & $1.0\times$ & 58.5 \\
    + Smaller vocabulary & 0.96 & $1.2\times$ & 58.6 \\
    + 8-bit weights & 0.66 & $1.8\times$ & 58.4 \\
    \rowcolor{oursrow}+ Speculative decoding through code templates & \textbf{0.22} & $\mathbf{5.4\times}$ & 58.3 \\
    \bottomrule[1pt]
  \end{tabular}%
  }
\end{table}

\paragraph{Smaller vocabulary.}
The output layer of the backbone scores all $248{,}320$ tokens of its vocabulary at every pass, although the cells use a small part of it. We keep the output rows of $32{,}842$ tokens, which include every token id below $32{,}768$, the special tokens, and every token in the training data, and drop the rest, so each pass reads $135$\,MB of output weights instead of $1.02$\,GB. The time per turn falls from $1.17$\,s to $0.96$\,s.

\paragraph{8-bit weights.}
We round the weights of most linear layers of the language model to 8 bits, with one scale per group of $128$ weights, and keep the activations, the output layer, and the vision encoder in 16 bits. This halves the bytes these layers read per pass and needs no calibration data; the time per turn falls to $0.66$\,s.

\begin{figure}[!htbp]
  \centering
  \includegraphics[width=\linewidth]{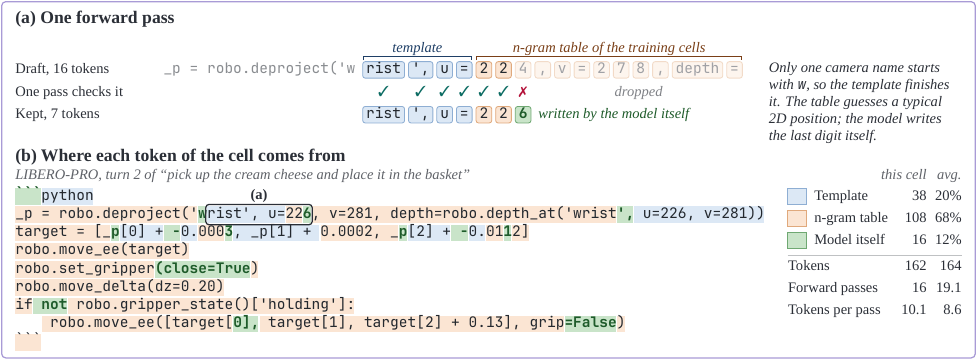}
  \caption{Speculative decoding through code templates on a \liberopro cell, with \textbf{(a)}~one forward pass and \textbf{(b)}~the source of each token in the cell, where the box marks the tokens of (a).}
  \label{fig:specdec}
\end{figure}

\paragraph{Speculative decoding through code templates.}
Most tokens of a cell follow from the code template and the cells seen in training (\textbf{Fig.\,\ref{fig:specdec}}): Function and argument names, camera names, brackets, the format of each number, and whole lines that recur across tasks. Speculative decoding~\citep{leviathan2023fast,chen2023accelerating} exploits such predictable text: A small draft model proposes the next $k$ tokens, and one forward pass of the model checks all of them at once. Since we decode greedily, the pass keeps the longest prefix of the draft that matches the model's greedy choices and then appends the model's own next token.
Instead of a separate draft model, we draft from code, with two sources that run on the CPU (Fig.\,\ref{fig:specdec}): Template rules and an $n$-gram table of the training data.
\textit{Template rules} give the characters that the code template forces next. For instance, after \texttt{depth=robo.depth\_at(\textquotesingle wrist\textquotesingle,} the template forces \texttt{u=226, v=281))}, which repeats the 2D position given to \texttt{robo.deproject}.
\textit{The $n$-gram table}, in the spirit of retrieval-based drafting~\citep{he2024rest}, records which token most often follows each short context in the training data. To draft, we look up the longest context of the current text that the table contains, append its most frequent next token, and repeat.
Each pass drafts up to $k = 16$ tokens: First those the template rules force, then the table's continuation. Drafting takes about $0.1$\,ms per pass on the CPU, against $7.2$\,ms for a pass of {\oursmodel} on the GPU.

With these drafts, a forward pass yields $8.6$ tokens on average instead of one, and a turn takes $0.22$\,s, $5.4\times$ faster than with 16-bit weights alone (Table\,\ref{tab:speed}). Only $12\%$ of the tokens are written by the model, mostly digits of 2D positions and 3D offsets that depend on the current images; the rest come from template rules and the $n$-gram table (Fig.\,\ref{fig:specdec}(b)).

\begin{wrapfigure}{r}{3.05in}
  \vspace{-1.85pt}%
  \centering
  \includegraphics{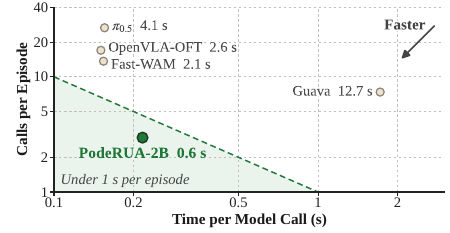}
  \caption{
  Model time per successful episode on one RTX A6000 at batch size $1$: Time per model call (horizontal axis) times calls per episode (vertical axis), both on log scales.}
  \label{fig:speed_vla}
\end{wrapfigure}
\paragraph{Success rate and time per episode.}
A drafted token is kept only if it is the model's own greedy choice, so the drafts do not change what the model writes. Across $4{,}000$ \liberopro episodes per setting, success stays between $58.3\%$ and $58.6\%$ (Table\,\ref{tab:speed}). Compared with end-to-end policies, {\oursmodel} takes longer per call but needs fewer calls per episode (\textbf{Fig.\,\ref{fig:speed_vla}}): A call of an end-to-end policy returns one action chunk in about $0.15$\,s, but a successful \libero episode needs $14$ to $27$ such calls and only about $3$ turns of {\oursmodel}. Over a successful episode, {\oursmodel} therefore spends $0.6$\,s on the model, against $2.1$--$4.1$\,s for $\pi_{0.5}$, OpenVLA-OFT, and Fast-WAM and $12.7$\,s for Guava.

\section{Experiments}
\label{sec:experiments}

\subsection{Experimental setup}
\label{sec:setup}

\paragraph{Models, datasets, and training setups.}
{\oursmodel} is built on RynnBrain1.1-2B~\citep{li2026rynnbrain} as the VLM backbone. For datasets, \libero~\citep{liu2023libero} has four suites, Spatial, Object, Goal, and Long ($10$ tasks each), and \robodojo~\citep{chen2026robodojo} comprises $42$ bimanual tasks. We train one LoRA model per benchmark ($r=64$, $\alpha=128$, dropout $0.05$, BF16) for $20$ epochs with global batch size $32$ ($\mathrm{lr}=3\times 10^{-4}$, cosine schedule with $5\%$ warmup). In each recovery trajectory, the perturbed turn with the missed grasp is masked from the loss but stays in the context, so {\oursmodel} sees the miss and its state feedback.

\paragraph{Evaluation and baselines.}
Following each benchmark's official protocol, we evaluate on \libero~\citep{liu2023libero} and \liberopro~\citep{zhou2025liberopro} using \textit{success rate} (\textbf{SR}, \%), and on \robodojo~\citep{chen2026robodojo} using SR and \textit{progress score} (\textbf{Score}, $0$--$100$), running in our harness without external detectors, VLAs, or frontier models. On \liberopro, we evaluate the position and task perturbations of the Spatial, Object, Goal, and Long suites, report their mean per suite, and average over the three suites without Long and over all four. On \robodojo, we report the average over five dimensions: Generalization, Precision, Long-Horizon, Memory, and Open.
We decode greedily. We compare {\ours} with three groups of methods. The \textit{End-to-End Policies} are the VLAs OpenVLA~\citep{kim2024openvla}, $\pi_0$~\citep{black2024pi0}, $\pi_{0.5}$~\citep{black2025pi0}, and X-VLA~\citep{zheng2025xvla} and the WAMs ResWAM~\citep{fan2026reswam} and VPP2~\citep{guo2026vpp2}; for $\pi_{0.5}$, we report both the official and the RLinf~\citep{yu2025rlinf} checkpoints. The \textit{Frontier-Model Agents} are CaP-X~\citep{fu2026capx}, Pigey-Agent~\citep{galanti2026pigey}, CaAP~\citep{huang2026caap}, RoboDuo~\citep{wang2026roboduo}, RoboProbe~\citep{zhang2026roboprobe}, and uni-robot-agent~\citep{yuan2026openrua}. The \textit{Compact VLM Agents} are Guava~\citep{liu2026guava}, RoMA~\citep{hu2026roma}, and PEAR~\citep{tang2026pear}.

\subsection{Main results}
\label{sec:main_results}

\begin{table}[!htbp]
  \centering
  \caption{Success rates (\%) on \libero~\citep{liu2023libero} (\textit{Orig.}: Average over its four suites) and \liberopro~\citep{zhou2025liberopro} (mean of the position and task perturbations), with averages (\textit{Avg.}) over the three suites without Long and over all four suites. \best{Best} and \second{second-best} results are in \best{bold} and \second{underlined}; `--' denotes unreported results.}
  \label{tab:libero_main}
  \footnotesize
  \setlength{\tabcolsep}{2.6pt}
  \renewcommand{\arraystretch}{0.96}
  \adjustbox{max width=\linewidth}{%
  \begin{tabular}{l|c|c|cccc!{\dashedvrule}cc}
    \toprule[1pt]
    \multirow{2}{*}{Method} & \multirow{2}{*}{Model} & \multirow{2}{*}{Orig.} & \multicolumn{4}{c!{\dashedvrule}}{\liberopro} & \multicolumn{2}{c}{Avg.} \\
    & & & Spat. & Obj. & Goal & Long & w/o Long & All \\
    \midrule
    \rowcolor{vlarow}\multicolumn{9}{l}{\textit{End-to-End Policies}} \\
    \rowcolor{vlarow}OpenVLA~\citep{kim2024openvla} & 7B VLA & 76.5 & 0.0 & 0.0 & 0.0 & 0.0 & 0.0 & 0.0 \\
    \rowcolor{vlarow}$\pi_0$~\citep{black2024pi0} & 3.3B VLA & 94.2 & 0.0 & 0.0 & 0.0 & 0.0 & 0.0 & 0.0 \\
    \rowcolor{vlarow}$\pi_{0.5}$~\citep{black2025pi0} & 3.4B VLA & 96.9 & 10.5 & 9.0 & 19.0 & 4.5 & 12.8 & 10.8 \\
    \rowcolor{vlarow}X-VLA~\citep{zheng2025xvla} & 0.9B VLA & \second{98.1} & 0.0 & 5.0 & 5.0 & 5.0 & 3.3 & 3.8 \\
    \rowcolor{vlarow}$\pi_{0.5}$ (RLinf)~\citep{yu2025rlinf} & 3.4B VLA & 95.3 & 50.5 & 74.5 & 43.5 & \best{31.5} & 56.2 & \second{50.0} \\
    \rowcolor{vlarow}VPP2~\citep{guo2026vpp2} & 14B WAM & \best{98.8} & 56.0 & 52.5 & 46.0 & 25.5 & 51.5 & 45.0 \\
    \midrule
    \rowcolor{coderow}\multicolumn{9}{l}{\textit{Frontier-Model Agents}} \\
    \rowcolor{coderow}CaP-X~\citep{fu2026capx} & Gemini 3 Pro & -- & 13.0 & 20.0 & 21.5 & 3.8 & 18.2 & 14.6 \\
    \rowcolor{coderow}Pigey-Agent~\citep{galanti2026pigey} & Opus 4.7 & -- & \best{73.0} & 54.0 & 33.0 & -- & 53.3 & -- \\
    \rowcolor{coderow}CaAP~\citep{huang2026caap} & DeepSeek-V4.1-Flash & -- & 59.7 & 57.6 & 44.4 & -- & 53.9 & -- \\
    \rowcolor{coderow}RoboDuo~\citep{wang2026roboduo} & GPT-6 Astra & -- & 69.0 & 42.0 & 38.0 & 23.0 & 49.7 & 43.0 \\
    \midrule
    \rowcolor{agentrow}\multicolumn{9}{l}{\textit{Compact VLM Agents}} \\
    \rowcolor{agentrow}Guava~\citep{liu2026guava} & 4B VLM & -- & 25.5 & 60.0 & 38.5 & -- & 41.3 & -- \\
    \rowcolor{agentrow}RoMA~\citep{hu2026roma} & 27B VLM & -- & \second{70.8} & 53.4 & 44.0 & -- & 56.1 & -- \\
    \rowcolor{agentrow}PEAR~\citep{tang2026pear} & 27B VLM & 74.4 & 68.1 & \second{82.1} & \second{47.5} & -- & \second{65.9} & -- \\
    \midrule
    \rowcolor{oursrow}\textbf{\ours} & \textbf{\oursmodel} & 90.2 & 66.7 & \best{87.9} & \best{50.6} & \second{29.5} & \best{68.4} & \best{58.7} \\
    \bottomrule[1pt]
  \end{tabular}%
  }
\end{table}

\paragraph{Results on \libero and \liberopro.}
In \textbf{Table\,\ref{tab:libero_main}}, we show that {\oursmodel} is more robust to distribution shifts than the compared methods. On \libero, {\oursmodel} reaches $90.2\%$ SR. Under the \liberopro perturbations, it keeps $68.4\%$ without Long and $58.7\%$ with it, above the end-to-end policies (at most $56.2\%$ and $50.0\%$) and the frontier-model and compact VLM agents. End-to-end policies rely on action sequences memorized from the training scenes, so they keep executing them when object positions or task instructions change~\citep{zhou2025liberopro}. {\oursmodel} instead finds the target named by the instruction in the current image at every turn, and code computes the motion from it, so its motion changes with the scene and the instruction. Against the agents, the 3D offset makes the difference: {\oursmodel} learns from code-engine data where to contact each object, and removing the offset costs the most SR in the \robodojo ablation (\textbf{\cref{sec:ablation}}).

\begin{table*}[!htbp]
  \centering
  \caption{Success rates (SR, \%) and progress scores (Score) on \robodojo~\citep{chen2026robodojo} across its five dimensions and their average (\textit{Avg.}). Formatting follows Table\,\ref{tab:libero_main}.}
  \label{tab:robodojo_main}
  \footnotesize
  \setlength{\tabcolsep}{2.0pt}
  \renewcommand{\arraystretch}{0.94}
  \adjustbox{max width=\textwidth}{%
  \begin{tabular}{l|c|cc|cc|cc|cc|cc!{\dashedvrule}cc}
    \toprule[1pt]
    \multirow{2}{*}{Method} & \multirow{2}{*}{Model} & \multicolumn{2}{c|}{Generalization} & \multicolumn{2}{c|}{Precision} & \multicolumn{2}{c|}{Long-Horizon} & \multicolumn{2}{c|}{Memory} & \multicolumn{2}{c!{\dashedvrule}}{Open} & \multicolumn{2}{c}{Avg.} \\
    & & SR & Score & SR & Score & SR & Score & SR & Score & SR & Score & SR & Score \\
    \midrule
    \rowcolor{vlarow}\multicolumn{14}{l}{\textit{End-to-End Policies}} \\
    \rowcolor{vlarow}$\pi_0$~\citep{black2024pi0} & 3.3B VLA & 2.56 & 3.94 & 0.75 & 3.56 & 2.00 & 6.19 & 2.11 & 3.47 & 0.25 & 0.25 & 1.53 & 3.48 \\
    \rowcolor{vlarow}$\pi_{0.5}$~\citep{black2025pi0} & 3.4B VLA & 8.17 & 13.37 & 5.50 & 12.40 & 14.67 & 23.54 & 4.56 & 5.78 & 1.67 & 1.98 & 6.91 & 11.41 \\
    \rowcolor{vlarow}ResWAM~\citep{fan2026reswam} & 2.3B WAM & 6.50 & 9.12 & \best{14.75} & \second{21.31} & \second{15.75} & \second{25.52} & 9.00 & 9.97 & 1.00 & 1.14 & 9.40 & 13.41 \\
    \midrule
    \rowcolor{coderow}\multicolumn{14}{l}{\textit{Frontier-Model Agents}} \\
    \rowcolor{coderow}RoboProbe~\citep{zhang2026roboprobe} & GPT-5.5 & 0.00 & 0.19 & 0.00 & 0.42 & 0.00 & 0.51 & 1.67 & 1.67 & 2.75 & 2.87 & 0.88 & 1.13 \\
    \rowcolor{coderow}RoboProbe~\citep{zhang2026roboprobe} & DeepSeek-V4.1-Flash & 1.67 & 2.42 & 0.00 & 1.75 & 0.00 & 2.12 & 1.67 & 2.17 & 6.25 & 6.50 & 1.92 & 2.99 \\
    \rowcolor{coderow}RoboProbe~\citep{zhang2026roboprobe} & GPT-6 Astra & \best{30.50} & \best{33.36} & 4.00 & 12.65 & 8.25 & 21.45 & 38.67 & 43.04 & 31.00 & 34.36 & 22.48 & 28.97 \\
    \rowcolor{coderow}uni-robot-agent~\citep{yuan2026openrua} & DeepSeek-V4.1-Flash & \second{18.06} & \second{21.88} & 12.50 & 19.79 & 10.42 & 25.31 & \second{41.67} & \second{45.56} & \second{37.50} & \second{38.54} & \second{24.03} & \second{30.22} \\
    \midrule
    \rowcolor{agentrow}\multicolumn{14}{l}{\textit{Compact VLM Agents}} \\
    \rowcolor{agentrow}PEAR~\citep{tang2026pear} & 27B VLM & 0.00 & -- & 0.00 & -- & 0.00 & -- & 5.00 & -- & 22.50 & -- & 5.50 & -- \\
    \midrule
    \rowcolor{oursrow}\textbf{\ours} & \textbf{\oursmodel} & 14.00 & 16.09 & \second{14.50} & \best{23.86} & \best{30.25} & \best{43.55} & \best{52.67} & \best{52.95} & \best{39.00} & \best{42.61} & \best{30.08} & \best{35.81} \\
    \bottomrule[1pt]
  \end{tabular}%
  }
\end{table*}

\paragraph{Results on bimanual \robodojo.}
In \textbf{Table\,\ref{tab:robodojo_main}}, we show that {\oursmodel} also handles bimanual tasks. On \robodojo, {\oursmodel} reaches $30.08\%$ SR ($35.81$ Score) on average. This is above the end-to-end policies $\pi_0$, $\pi_{0.5}$, and ResWAM (at most $9.40\%$) and far above the compact VLM agent PEAR ($5.50\%$). With 2B parameters, {\oursmodel} also exceeds the frontier-model agents built on GPT-6 Astra, DeepSeek-V4.1-Flash, and GPT-5.5: Its SR and Score are above all of them (at most $24.03\%$ and $30.22$). Memory is its strongest dimension ($52.67\%$, against $9.00\%$ for ResWAM, a WAM of similar size), because its code history keeps what it has seen, such as block colors and slot positions, in Python variables; the ablation in \cref{sec:ablation} confirms this.

\begin{figure*}[!htbp]
  \centering
  \includegraphics[width=\textwidth]{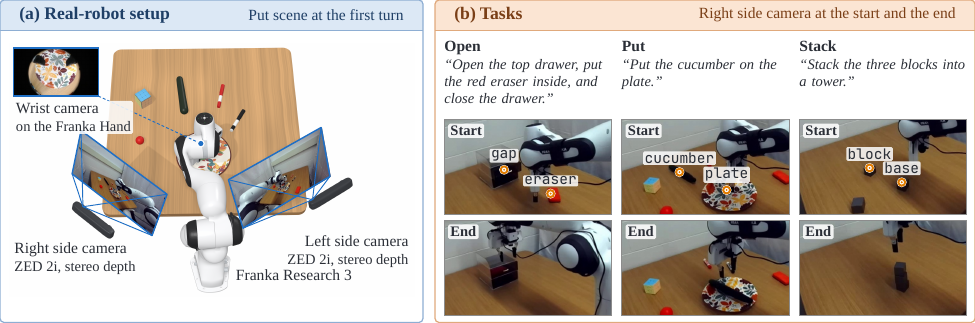}
  \caption{\footnotesize
  Real-world setup and tasks, with \textbf{(a)} the layout of the robot and the cameras and \textbf{(b)} the three real-world test tasks.}
  \label{fig:real_setup}
\end{figure*}

\paragraph{Real-world manipulation.}
As shown in \textbf{Table\,\ref{tab:real}}, {\oursmodel} also 
achieves strong performance on a real-world Franka Research~3 
robotic arm, with further experimental details provided in 
\textbf{\cref{app:real}}.
Averaged over the three tasks, {\oursmodel} succeeds in $84.4\%$ of trials, $14.4$ points above $\pi_{0.5}$, the strongest end-to-end policy, and it is the best on every task. Its margin is largest on \textit{Stack}, the task that needs the most precise placement: $63.3\%$ against $43.3\%$ for $\pi_{0.5}$.
In addition,
\textbf{\cref{fig:real_setup}(a)} shows the setup: Two ZED~2i stereo cameras on the right and left sides provide images and stereo depth, and a wrist camera on the Franka Hand gives an extra view without depth. \textbf{\cref{fig:real_setup}(b)} shows the start and end of the three tasks: \textit{Open} (``Open the top drawer, put the red eraser inside, and close the drawer.''), \textit{Put} (``Put the cucumber on the plate.''), and \textit{Stack} (``Stack the three blocks into a tower.'').

\begin{figure*}[!htbp]
  \centering
  \includegraphics[width=\textwidth]{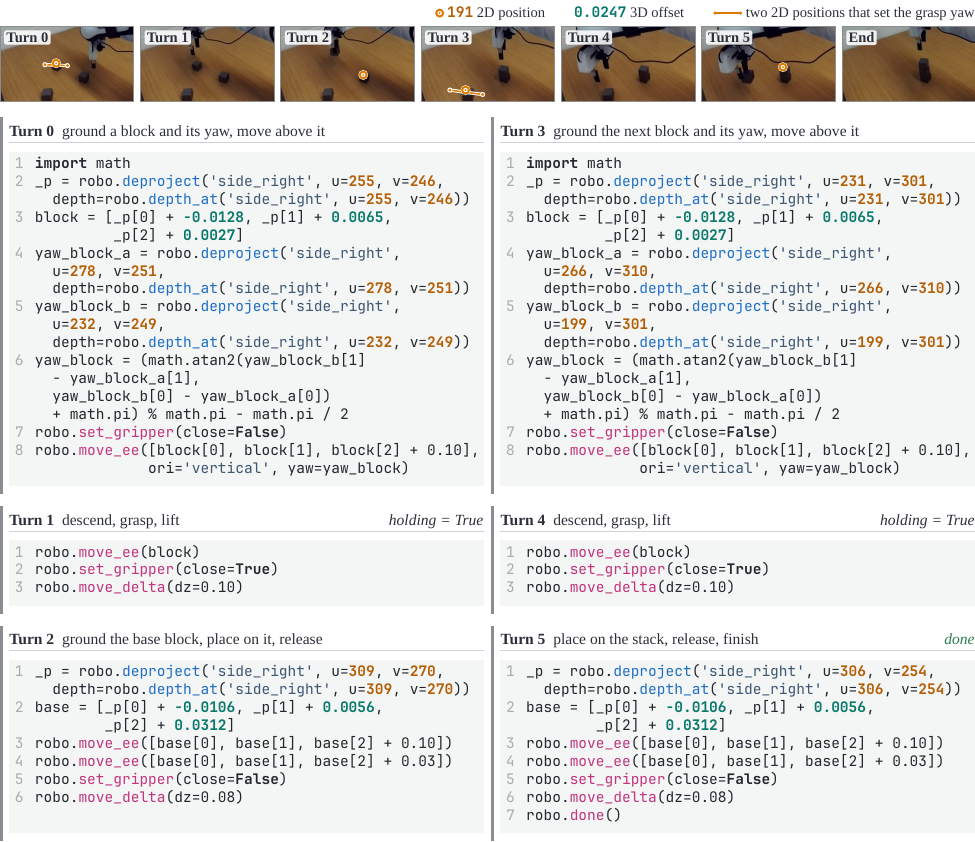}
  \caption{\footnotesize
  Real-world test episode of {\oursmodel} on \textit{Stack} (``Stack the three blocks into a tower''), with the right side camera frame at each turn and at the end (top) and the cell of each turn (bottom).}
  \label{fig:real_stack}
\end{figure*}

\textbf{\cref{fig:real_stack}} shows a \textit{Stack} test episode. {\oursmodel} stacks the blocks in six turns, two pick-and-place cycles of three turns each. Before each placement, it grounds the current tower in the image, so the deprojected 3D point gives the tower's current height, and the same 3D offset sets where to release. End-to-end policies have to infer this height from images alone, and \textit{Stack} is their weakest task in Table\,\ref{tab:real}.

\begin{table}[!htbp]
  \centering
  \caption{Success rates (\%) on three real-world tasks with a Franka Research~3 arm (30 trials per task). Best in bold, second underlined.}
  \label{tab:real}
  \footnotesize
  \setlength{\tabcolsep}{3.4pt}
  \renewcommand{\arraystretch}{0.96}
  \adjustbox{max width=\linewidth}{%
  \begin{tabular}{l|c|ccc!{\dashedvrule}c}
    \toprule[1pt]
    Method & Model & Open & Put & Stack & Avg. \\
    \midrule
    \rowcolor{vlarow}Fast-WAM~\citep{yuan2026fast} & 12.4B WAM & 56.7 & 63.3 & 30.0 & 50.0 \\
    \rowcolor{vlarow}GR00T-N1.6~\citep{bjorck2025gr00t} & 3.3B VLA & 60.0 & 76.7 & 23.3 & 53.3 \\
    \rowcolor{vlarow}LaWAM~\citep{chen2026lawam} & 2.6B WAM & \second{80.0} & \second{90.0} & 36.7 & 68.9 \\
    \rowcolor{vlarow}$\pi_{0.5}$~\citep{black2025pi0} & 3.4B VLA & \second{80.0} & 86.7 & \second{43.3} & \second{70.0} \\
    \midrule
    \rowcolor{oursrow}\textbf{\ours} & \textbf{\oursmodel} & \best{93.3} & \best{96.7} & \best{63.3} & \best{84.4} \\
    \bottomrule[1pt]
  \end{tabular}%
  }
\end{table}

\subsection{Ablation studies}
\label{sec:ablation}

\begin{figure}[!htbp]
  \centering
  \includegraphics{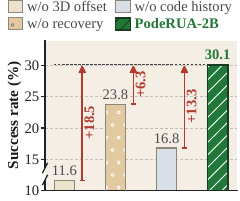}
  \caption{Ablations on \robodojo (average over the five dimensions), success rate (\%), with arrows marking the gain of {\oursmodel} over each ablation. \textit{w/o 3D offset} sets the 3D offset to zero in every training cell, so the gripper moves to the surface point; \textit{w/o recovery} trains without failure-recovery trajectories; \textit{w/o code history} removes the cells of earlier turns from the model's context.}
  \label{fig:robodojo_ablation}
\end{figure}

In \textbf{Fig.\,\ref{fig:robodojo_ablation}}, we show that the 3D offset and the recovery trajectories both help, and the 3D offset helps most. \textit{w/o 3D offset} writes $\bdelta^\star = \mathbf{0}$ (\cref{eq:gt_offset}) into every cell, so the TCP moves straight to the surface point; \textit{w/o recovery} replaces the recovery trajectories with normal ones, keeping the number of trajectories. Without the 3D offset, \robodojo SR falls from $30.08\%$ to $11.58\%$, because deprojection gives a point on the object's surface rather than the contact point inside it, so grasps and placements end at the wrong height or position. Without recovery trajectories, SR falls to $23.83\%$.

In Fig.\,\ref{fig:robodojo_ablation}, we also show that the code history helps. \textit{w/o code history} removes the earlier cells of an episode from the model's context, in training and at test time, but keeps the state feedback of each turn. Without the code history, \robodojo SR drops from $30.08\%$ to $16.83\%$, most on Memory ($52.67\% \to 23.33\%$): The earlier cells and the variables they define are how {\oursmodel} remembers what it has seen, such as block colors and slot positions.

\section{Conclusion}
\label{sec:conclusion}

We presented {\ours}, a robot-use agent built on code at every stage: {\oursmodel} acts by writing code inside a harness, code engines write its training data, and code templates speed up its decoding, all without external detectors or frontier models. With 2D positions and 3D offsets written in code, and with code engines that apply 3D-to-2D contact grounding and failure-recovery synthesis offline, {\oursmodel} covers all 82 tasks on \libero, \liberopro, and \robodojo with one model per benchmark and retains $58.7\%$ success under the \liberopro perturbations, where the compared end-to-end policies retain at most $50.0\%$; with a smaller vocabulary, 8-bit weights, and speculative decoding through code templates, it needs $0.22$\,s per turn. Future work can extend {\ours} to more real-world tasks and to deformable and mobile manipulation.

\section*{Impact Statement}
This paper presents work whose goal is to advance robot learning. \oursmodel runs locally without frontier-model calls or external detectors, which lowers the cost of deploying code-generating robot policies and keeps camera data off third-party servers. Robot manipulation policies can damage objects or injure people if they act on wrong predictions; our real-world experiments ran inside a fixed workspace box with a speed limit and under human supervision, and broader real-world use would require further safety checks such as collision checking. We do not foresee other societal consequences that must be specifically highlighted here.

\bibliography{main}
\bibliographystyle{iclr2025_conference}

\clearpage
\newpage
\appendix

\crefalias{section}{appendix}
\crefalias{subsection}{appendix}
\crefalias{subsubsection}{appendix}
\setcounter{table}{0}
\setcounter{figure}{0}
\renewcommand{\thetable}{A\arabic{table}}
\renewcommand{\theHtable}{A\arabic{table}}
\renewcommand{\thefigure}{A\arabic{figure}}
\renewcommand{\theHfigure}{A\arabic{figure}}

\section{Derivations for Data Synthesis and Inference}
\label{app:matrix_math}

We give the derivations for data synthesis and inference, where $\star$ marks ground-truth quantities in data synthesis and $\tilde{\cdot}$ marks predicted quantities at inference. \textbf{\cref{app:sub_notation}} lists the variables; \textbf{\cref{app:sub_cam_matrices}} gives the camera intrinsics and extrinsics; \textbf{\cref{app:sub_synthesis_math}} derives the projection, deprojection, and 3D offset for data synthesis; and \textbf{\cref{app:sub_inference_math}} derives the deprojection, contact point, and IK for inference.

\subsection{Variable summary}
\label{app:sub_notation}

\textbf{Table\,\ref{tab:app_notation}} lists the variables of data synthesis and inference, pairing ground-truth quantities ($\star$) with their predictions ($\tilde{\cdot}$).

\begin{table}[!htbp]
  \centering
  \caption{
  Variables used in data synthesis and inference, where ground-truth quantities ($\star$) and predicted quantities ($\tilde{\cdot}$) are paired in the same row.}
  \label{tab:app_notation}
  \footnotesize
  \setlength{\tabcolsep}{5.5pt}
  \renewcommand{\arraystretch}{0.90}
  \resizebox{\textwidth}{!}{%
  \begin{tabular}{l|l|l}
    \toprule[1pt]
    \textbf{Variable (Data Synthesis / Inference)} & \textbf{Domain} & \multicolumn{1}{c}{\textbf{Definition}} \\
    \midrule
    \rowcolor{syninput}\multicolumn{3}{l}{\textit{\textbf{1.\ Environment, Camera, and Robot Kinematics Parameters}}} \\
    \rowcolor{syninput}$\mathcal{I}_t,\, D_t,\, s_t,\, \mathcal{T}$ & -- & Multi-view RGB frames $\mathcal{I}_t$, depth map $D_t$, state feedback $s_t = (\bp_{\mathrm{tcp}}, w_{\mathrm{grip}}, b_{\mathrm{hold}}, b_{\mathrm{done}})$, and task instruction $\mathcal{T}$ at turn~$t$. \\
    \rowcolor{syninput}$H, W, \theta_{\mathrm{fovy}}, (f_x, f_y), (c_x, c_y)$ & $\mathbb{R}_+$ & Image height $H$, width $W$ ($448\times 448$), vertical field-of-view $\theta_{\mathrm{fovy}}$, focal lengths $(f_x, f_y)$, and principal point $(c_x, c_y)$. \\
    \rowcolor{syninput}$\bK,\, \bK^{-1},\, \widetilde{\bK}^{-1}$ & $\mathbb{R}^{3\times 3} / \mathbb{R}^{4\times 4}$ & Pinhole camera intrinsics $\bK$, analytical inverse $\bK^{-1}$, and homogeneous inverse $\widetilde{\bK}^{-1} = \mathrm{diag}(\bK^{-1}, 1)$. \\
    \rowcolor{syninput}$\bq_t,\, \bq^\star \in [\bq_{\min}, \bq_{\max}]$ & $\mathbb{R}^{n_q}$ & Current robot joint angles $\bq_t$ at turn~$t$ and target joint angles $\bq^\star$ from IK within joint limits. \\
    \rowcolor{syninput}$\bt_{\mathrm{cam}}(\bq_t),\, \bR_{\mathrm{gl}}(\bq_t),\, \bR_{\mathrm{cv}}(\bq_t)$ & $\mathbb{R}^3 / \mathrm{SO}(3)$ & Camera optical center $\bt_{\mathrm{cam}}(\bq_t)$ and orientation in OpenGL ($\bR_{\mathrm{gl}}$) and OpenCV ($\bR_{\mathrm{cv}}$) conventions via FK. \\
    \rowcolor{syninput}$\bT_{\mathrm{world}\leftarrow\mathrm{cam}}(\bq_t),\, \bT_{\mathrm{cam}\leftarrow\mathrm{world}}(\bq_t)$ & $\mathrm{SE}(3)$ & Homogeneous $4\times 4$ camera-to-world and world-to-camera rigid coordinate transformations at joint angles $\bq_t$. \\
    \midrule
    \rowcolor{synpixel}\multicolumn{3}{l}{\textit{\textbf{2.\ Paired Ground-Truth ($\star$, Data Synthesis) and Predicted ($\tilde{\cdot}$, Inference) Spatial and Code Variables}}} \\
    \rowcolor{synpixel}$(u^\star, v^\star) \;\;/\;\; (\tilde{u}, \tilde{v})$ & $\mathbb{Z}^2$ & Ground-truth / predicted 2D position on the camera image ($[0, W-1]\times[0, H-1]$). \\
    \rowcolor{synpixel}$d^\star \;\;/\;\; \tilde{d}$ & $\mathbb{R}_+$ & Depth from \texttt{robo.depth\_at} on $D_t$ at 2D position $(u^\star, v^\star)$ or $(\tilde{u}, \tilde{v})$. \\
    \rowcolor{synpixel}$\bp_s^\star = [x_s^\star, y_s^\star, z_s^\star]^\top \;\;/\;\; \tilde{\bp}_s = [\tilde{x}_s, \tilde{y}_s, \tilde{z}_s]^\top$ & $\mathbb{R}^3$ & Ground-truth / predicted surface point in the world frame. \\
    \rowcolor{synpixel}$\hat{\bp}_s = [\hat{x}_s, \hat{y}_s, \hat{z}_s]^\top$ & $\mathbb{R}^3$ & Surface point deprojected from $(u^\star, v^\star)$ with depth $d^\star$ in data synthesis. \\
    \rowcolor{synpixel}$[X_c^\star, Y_c^\star, Z_c^\star]^\top$ & $\mathbb{R}^3$ & Surface point $\bp_s^\star$ in the OpenCV camera frame ($Z_c^\star > 0$). \\
    \rowcolor{synpixel}$\bdelta^\star = [\delta_x^\star, \delta_y^\star, \delta_z^\star]^\top \;\;/\;\; \tilde{\bdelta} = [\tilde{\delta}_x, \tilde{\delta}_y, \tilde{\delta}_z]^\top$ & $\mathbb{R}^3$ & Ground-truth / predicted 3D offset from the surface point to the contact point, in the world frame. \\
    \rowcolor{synpixel}$\bp_c^\star = [x_c^\star, y_c^\star, z_c^\star]^\top \;\;/\;\; \tilde{\bp}_c = [x, y, z]^\top$ & $\mathbb{R}^3$ & Ground-truth / predicted contact point ($\tilde{\bp}_c = \tilde{\bp}_s + \tilde{\bdelta}$) in the world frame. \\
    \rowcolor{synpixel}$c_t^\star \;\;/\;\; \tilde{c}_t$ & -- & Ground-truth / predicted Python cell at turn~$t$. \\
    \bottomrule[1pt]
  \end{tabular}%
  }
  \vspace{4pt}
\end{table}

\subsection{Camera intrinsics and forward-kinematics extrinsics}
\label{app:sub_cam_matrices}

\paragraph{Camera intrinsics $\bK$ and analytical inverse $\bK^{-1}$.}
For each global and wrist camera in \libero~\citep{liu2023libero} and bimanual \robodojo~\citep{chen2026robodojo} rendered at resolution $H \times W$ ($448 \times 448$) with vertical field-of-view $\theta_{\mathrm{fovy}}$, the focal lengths $(f_x, f_y)$ and principal point $(c_x, c_y)$ are given by
\begin{equation*}
  f_x = f_y = \frac{H/2}{\tan(\theta_{\mathrm{fovy}}/2)}, \quad c_x = \frac{W-1}{2}, \quad c_y = \frac{H-1}{2}.
\end{equation*}%
The resulting $3\times 3$ pinhole camera intrinsics $\bK$ and its inverse $\bK^{-1}$ take the upper-triangular closed forms (\textbf{Eq.\,\eqref{eq:app_K_inv}}):
\begin{equation}
  \bK = \begin{bmatrix} f_x & 0 & c_x \\ 0 & f_y & c_y \\ 0 & 0 & 1 \end{bmatrix}, \quad
  \bK^{-1} = \begin{bmatrix} 1/f_x & 0 & -c_x/f_x \\ 0 & 1/f_y & -c_y/f_y \\ 0 & 0 & 1 \end{bmatrix}.
  \label{eq:app_K_inv}%
\end{equation}%

\paragraph{OpenGL-to-OpenCV axis conversion and $\mathrm{SE}(3)$ extrinsics.}
At joint angles $\bq_t$, FK in the simulator gives the camera optical center $\bt_{\mathrm{cam}}(\bq_t) \in \mathbb{R}^3$ and the $3\times 3$ OpenGL camera orientation $\bR_{\mathrm{gl}}(\bq_t) \in \mathrm{SO}(3)$ ($+X$ right, $+Y$ up, $-Z$ along the viewing axis). Converting to the OpenCV pinhole convention ($+X$ right, $+Y$ down, $+Z$ forward) flips the second and third columns via $\mathrm{diag}(1, -1, -1)$:
\begin{equation*}
  \bR_{\mathrm{cv}}(\bq_t) = \bR_{\mathrm{gl}}(\bq_t)\,\begin{bmatrix} 1 & 0 & 0 \\ 0 & -1 & 0 \\ 0 & 0 & -1 \end{bmatrix} \in \mathrm{SO}(3).
\end{equation*}%
Embedding $\bR_{\mathrm{cv}}(\bq_t)$ and $\bt_{\mathrm{cam}}(\bq_t)$ into $4\times 4$ homogeneous coordinates yields the camera-to-world transformation $\bT_{\mathrm{world}\leftarrow\mathrm{cam}}(\bq_t) \in \mathrm{SE}(3)$ and its inverse, the world-to-camera transformation $\bT_{\mathrm{cam}\leftarrow\mathrm{world}}(\bq_t) \in \mathrm{SE}(3)$ (\textbf{Eq.\,\eqref{eq:app_extrinsics}}):
\begin{equation}
  \begin{aligned}
    \bT_{\mathrm{world}\leftarrow\mathrm{cam}}(\bq_t) &= \begin{bmatrix} \bR_{\mathrm{cv}}(\bq_t) & \bt_{\mathrm{cam}}(\bq_t) \\ \mathbf{0}^\top & 1 \end{bmatrix}, \\
    \bT_{\mathrm{cam}\leftarrow\mathrm{world}}(\bq_t) &= \begin{bmatrix} \bR_{\mathrm{cv}}^\top(\bq_t) & -\bR_{\mathrm{cv}}^\top(\bq_t)\,\bt_{\mathrm{cam}}(\bq_t) \\ \mathbf{0}^\top & 1 \end{bmatrix}.
  \end{aligned}
  \label{eq:app_extrinsics}%
\end{equation}%

\subsection{Derivations for data synthesis}
\label{app:sub_synthesis_math}

During data synthesis (\cref{tab:synthesis_vs_inference}, right, and \cref{sec:grounding}), the code engine turns the ground-truth surface point $\bp_s^\star = [x_s^\star, y_s^\star, z_s^\star]^\top \in \mathbb{R}^3$ and contact point $\bp_c^\star = [x_c^\star, y_c^\star, z_c^\star]^\top \in \mathbb{R}^3$ from the simulator into the cell $c_t^\star$ in four steps:

\paragraph{World-to-camera rigid transformation.}
The surface point $\bp_s^\star = [x_s^\star, y_s^\star, z_s^\star]^\top$ in the world frame is mapped into 3D camera coordinates $[X_c^\star, Y_c^\star, Z_c^\star]^\top$ ($Z_c^\star > 0$) via the world-to-camera transformation $\bT_{\mathrm{cam}\leftarrow\mathrm{world}}(\bq_t)$ from \cref{eq:app_extrinsics}:
\begin{equation*}
  \begin{aligned}
    \begin{bmatrix} X_c^\star \\ Y_c^\star \\ Z_c^\star \\ 1 \end{bmatrix}
    &= \bT_{\mathrm{cam}\leftarrow\mathrm{world}}(\bq_t) \begin{bmatrix} x_s^\star \\ y_s^\star \\ z_s^\star \\ 1 \end{bmatrix} \\
    &= \begin{bmatrix} \bR_{\mathrm{cv}}^\top(\bq_t) & -\bR_{\mathrm{cv}}^\top(\bq_t)\,\bt_{\mathrm{cam}}(\bq_t) \\ \mathbf{0}^\top & 1 \end{bmatrix} \begin{bmatrix} x_s^\star \\ y_s^\star \\ z_s^\star \\ 1 \end{bmatrix}.
  \end{aligned}
\end{equation*}%

\paragraph{Perspective projection to 2D position $(u^\star, v^\star)$.}
Applying the intrinsics $\bK$ from \cref{eq:app_K_inv} to $[X_c^\star, Y_c^\star, Z_c^\star]^\top$, normalizing by optical depth $Z_c^\star$ via the perspective division operator $\Pi$, and rounding to nearest integer pixel indices yields $(u^\star, v^\star) \in [0, W-1] \times [0, H-1]$ (\textbf{Eq.\,\eqref{eq:app_syn_step2}}):
\begin{equation}
  \begin{aligned}
    Z_c^\star \begin{bmatrix} \hat{u}^\star \\ \hat{v}^\star \\ 1 \end{bmatrix} &= \begin{bmatrix} f_x & 0 & c_x \\ 0 & f_y & c_y \\ 0 & 0 & 1 \end{bmatrix} \begin{bmatrix} X_c^\star \\ Y_c^\star \\ Z_c^\star \end{bmatrix}, \\
    (u^\star, v^\star) &= \left(\left\lfloor \frac{f_x X_c^\star}{Z_c^\star} + c_x \right\rceil,\; \left\lfloor \frac{f_y Y_c^\star}{Z_c^\star} + c_y \right\rceil\right).
  \end{aligned}
  \label{eq:app_syn_step2}%
\end{equation}%

\paragraph{Depth and deprojection for $\hat{\bp}_s$.}
To match test-time execution, the code engine reads the depth $d^\star = \texttt{robo.depth\_at}(u^\star, v^\star)$ on the rendered depth map $D_t$ and deprojects the 2D position to the surface point $\hat{\bp}_s = [\hat{x}_s, \hat{y}_s, \hat{z}_s]^\top$ (\textbf{Eq.\,\eqref{eq:app_syn_step3}}):
\begin{equation}
  \begin{aligned}
    \begin{bmatrix} \hat{x}_s \\ \hat{y}_s \\ \hat{z}_s \\ 1 \end{bmatrix}
    &= \bT_{\mathrm{world}\leftarrow\mathrm{cam}}(\bq_t)\,\widetilde{\bK}^{-1} \begin{bmatrix} u^\star d^\star \\ v^\star d^\star \\ d^\star \\ 1 \end{bmatrix} \\
    &= \begin{bmatrix} \bR_{\mathrm{cv}}(\bq_t) & \bt_{\mathrm{cam}}(\bq_t) \\ \mathbf{0}^\top & 1 \end{bmatrix}
    \begin{bmatrix} (u^\star - c_x)d^\star / f_x \\ (v^\star - c_y)d^\star / f_y \\ d^\star \\ 1 \end{bmatrix}.
  \end{aligned}
  \label{eq:app_syn_step3}%
\end{equation}%

\paragraph{3D offset $\bdelta^\star$.}
Finally, the code engine subtracts the deprojected surface point $\hat{\bp}_s$ from the ground-truth contact point $\bp_c^\star = [x_c^\star, y_c^\star, z_c^\star]^\top$ to get the 3D offset $\bdelta^\star = [\delta_x^\star, \delta_y^\star, \delta_z^\star]^\top$ (\textbf{Eq.\,\eqref{eq:app_syn_step4}}):
\begin{equation}
  \bdelta^\star = \begin{bmatrix} \delta_x^\star \\ \delta_y^\star \\ \delta_z^\star \end{bmatrix} = \bp_c^\star - \hat{\bp}_s = \begin{bmatrix} x_c^\star - \hat{x}_s \\ y_c^\star - \hat{y}_s \\ z_c^\star - \hat{z}_s \end{bmatrix}.
  \label{eq:app_syn_step4}%
\end{equation}%
Pixel rounding in \cref{eq:app_syn_step2} and the depth reading in \cref{eq:app_syn_step3} can move $\hat{\bp}_s$ away from $\bp_s^\star$; because $\bdelta^\star$ is computed from $\hat{\bp}_s$, the ground-truth cell $c_t^\star = \mathrm{Template}(u^\star, v^\star, \bdelta^\star)$ still reaches $\bp_c^\star$.

\subsection{Derivations for inference}
\label{app:sub_inference_math}

At test time (\cref{tab:synthesis_vs_inference}, left, and \cref{sec:inner_vlm}), the ground-truth variables ($\bp_s^\star, \bp_c^\star, \bdelta^\star$) are not available. Each turn $t$ runs \cref{app:sub_synthesis_math} in reverse, in three steps:

\paragraph{Prediction of $(\tilde{u}, \tilde{v})$ and $\tilde{\bdelta}$.}
Conditioned on the images $\mathcal{I}_t$, state feedback $s_{1:t}$, code history $c_{0:t-1}$, and task instruction $\mathcal{T}$, {\oursmodel} generates the Python cell $\tilde{c}_t \sim \pi_{\bTheta}(\mathcal{I}_t, s_{1:t}, c_{0:t-1}, \mathcal{T})$, which contains the 2D position $(\tilde{u}, \tilde{v}) \in [0, W-1] \times [0, H-1]$ and the 3D offset $\tilde{\bdelta} = [\tilde{\delta}_x, \tilde{\delta}_y, \tilde{\delta}_z]^\top \in \mathbb{R}^3$.

\paragraph{Depth and deprojection for $\tilde{\bp}_s$.}
Executing $\tilde{c}_t$ reads the depth $\tilde{d} = \texttt{robo.depth\_at}(\tilde{u}, \tilde{v})$ on the current depth map $D_t$ and deprojects the 2D position to the surface point $\tilde{\bp}_s = [\tilde{x}_s, \tilde{y}_s, \tilde{z}_s]^\top$ (\textbf{Eq.\,\eqref{eq:app_inf_step2}}):
\begin{equation}
  \begin{aligned}
    \begin{bmatrix} \tilde{x}_s \\ \tilde{y}_s \\ \tilde{z}_s \\ 1 \end{bmatrix}
    &= \bT_{\mathrm{world}\leftarrow\mathrm{cam}}(\bq_t)\,\widetilde{\bK}^{-1} \begin{bmatrix} \tilde{u}\,\tilde{d} \\ \tilde{v}\,\tilde{d} \\ \tilde{d} \\ 1 \end{bmatrix} \\
    &= \begin{bmatrix} \bR_{\mathrm{cv}}(\bq_t) & \bt_{\mathrm{cam}}(\bq_t) \\ \mathbf{0}^\top & 1 \end{bmatrix}
    \begin{bmatrix} (\tilde{u} - c_x)\tilde{d} / f_x \\ (\tilde{v} - c_y)\tilde{d} / f_y \\ \tilde{d} \\ 1 \end{bmatrix}.
  \end{aligned}
  \label{eq:app_inf_step2}%
\end{equation}%

\paragraph{Contact point $\tilde{\bp}_c$ and IK.}
Adding the predicted 3D offset $\tilde{\bdelta} = [\tilde{\delta}_x, \tilde{\delta}_y, \tilde{\delta}_z]^\top$ to $\tilde{\bp}_s$ gives the contact point $\tilde{\bp}_c = [x, y, z]^\top$ in the world frame (\textbf{Eq.\,\eqref{eq:app_inf_step3}}), which \texttt{robo.move\_ee} reaches by IK within $[\bq_{\min},\, \bq_{\max}]$ (\textbf{Eq.\,\eqref{eq:app_dls_ik}}):
\begin{align}
  \tilde{\bp}_c = \begin{bmatrix} x \\ y \\ z \end{bmatrix} &= \tilde{\bp}_s + \tilde{\bdelta} \nonumber \\
  &= \bR_{\mathrm{cv}}(\bq_t) \begin{bmatrix} (\tilde{u} - c_x)\tilde{d} / f_x \\ (\tilde{v} - c_y)\tilde{d} / f_y \\ \tilde{d} \end{bmatrix} + \bt_{\mathrm{cam}}(\bq_t) + \begin{bmatrix} \tilde{\delta}_x \\ \tilde{\delta}_y \\ \tilde{\delta}_z \end{bmatrix}, \label{eq:app_inf_step3} \\
  \bq^\star &= \arg\min_{\bq \in [\bq_{\min},\, \bq_{\max}]} \big\|\mathrm{FK}(\bq) - \tilde{\bp}_c\big\|_2^2. \label{eq:app_dls_ik}%
\end{align}%

\clearpage

\section{Synthesized Normal and Recovery Training Trajectory Examples}
\label{app:traj_examples}

\begin{figure}[!htbp]
  \centering
  \includegraphics[width=\textwidth]{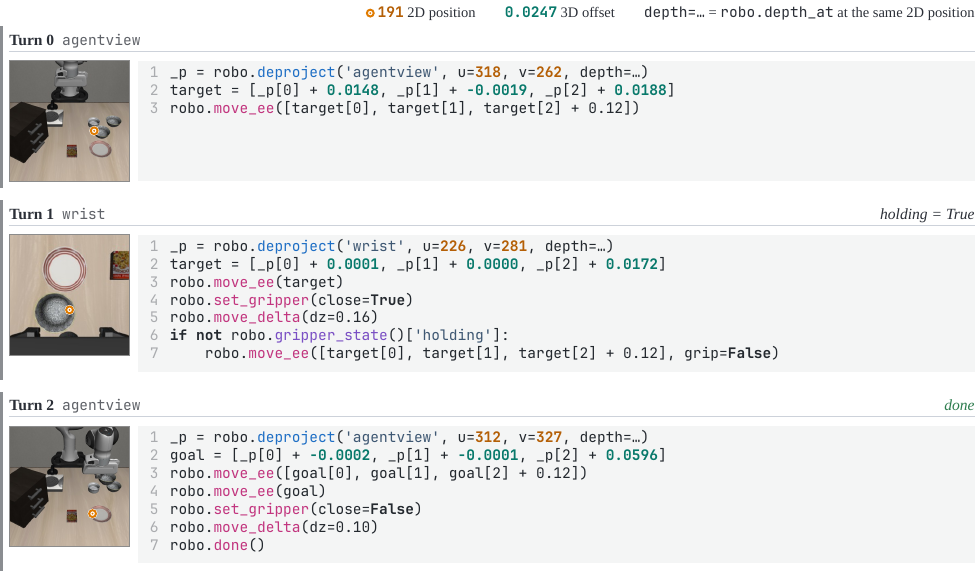}
  \caption{Synthesized normal training trajectory (3 turns) on \libero~\citep{liu2023libero} for the task ``Pick up the black bowl between the plate and the ramekin and place it on the plate.''}
  \label{fig:traj_examples_suppl}\label{fig:traj_libero_norm}
\end{figure}

\begin{figure}[!htbp]
  \centering
  \includegraphics[width=\textwidth]{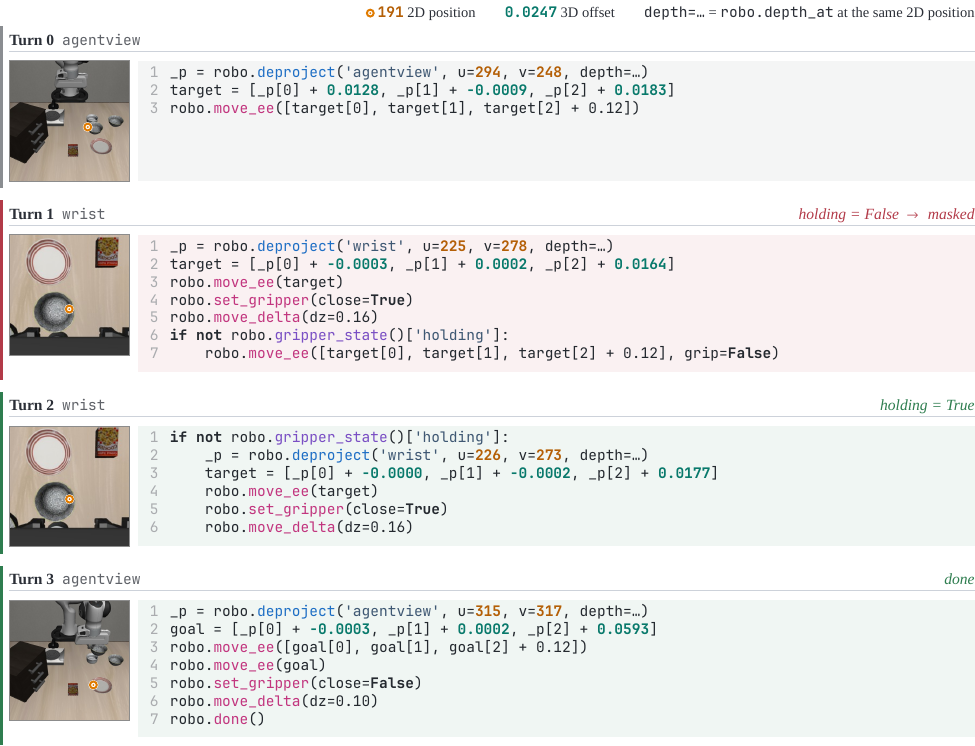}
  \caption{Synthesized recovery training trajectory (4 turns) on \libero~\citep{liu2023libero} for the task ``Pick up the black bowl between the plate and the ramekin and place it on the plate,'' in which Turn~1 is perturbed and masked from the loss.}
  \label{fig:traj_libero_rec}
\end{figure}

To show how the code engines of {\ours} turn simulator rollouts into multi-turn training data (\cref{sec:method}, \cref{fig:teaser}(b), and \cref{tab:synthesis_vs_inference}), \textbf{Figs.\,\ref{fig:traj_libero_norm}}--\textbf{\ref{fig:traj_robodojo_rec}} present the complete multi-turn records, including camera RGB frames $\mathcal{I}_t$ and ground-truth cells $c_t^\star$, for normal and recovery trajectories on \libero (\cref{fig:traj_libero_norm,fig:traj_libero_rec}) and bimanual \robodojo (\cref{fig:traj_examples_robodojo,fig:traj_robodojo_rec}). All four are episodes of the training set of \oursmodel.

\paragraph{Turn-by-turn walkthrough of \libero normal trajectory (\cref{fig:traj_libero_norm}).}
At Turn~0, starting from a fresh scene layout, the code engine projects the black bowl's surface point into the global camera at $(u^\star, v^\star) = (318, 262)$, adds the 3D offset $\bdelta^\star = [+0.0148, -0.0019, +0.0188]^\top$\,m to form \texttt{target}, and moves the TCP to $12$\,cm above it. At Turn~1, with the wrist camera above the bowl, the cell re-grounds the bowl at $(u^\star, v^\star) = (226, 281)$, adds $\bdelta^\star = [+0.0001, 0.0000, +0.0172]^\top$\,m to reach $\bp_c^\star$, closes the gripper (\texttt{close=True}), lifts by $16$\,cm (\texttt{dz=0.16}), and includes a holding check (\texttt{if not robo.gripper\_state()[\textquotesingle{}holding\textquotesingle{}]:}) that moves the open gripper back to $12$\,cm above the target if the grasp misses. Because the grasp succeeds ($b_{\mathrm{hold}} = \mathrm{True}$), Turn~2 grounds the plate on the global camera at $(312, 327)$ with offset $[-0.0002, -0.0001, +0.0596]^\top$\,m, places the bowl from $12$\,cm above, retracts by $10$\,cm, and calls \texttt{robo.done()}.

\paragraph{Turn-by-turn walkthrough of \libero recovery trajectory (\cref{fig:traj_libero_rec}).}
At Turn~0, the code engine grounds the black bowl on the global camera at $(u^\star, v^\star) = (294, 248)$ with offset $[+0.0128, -0.0009, +0.0183]^\top$\,m and hovers $12$\,cm above it. At Turn~1, the cell grounds the bowl on the wrist camera at $(225, 278)$ with offset $[-0.0003, +0.0002, +0.0164]^\top$\,m, while the code engine injects a horizontal perturbation $\bm{\epsilon}$ at the grasp so the fingers close on empty air ($b_{\mathrm{hold}} = \mathrm{False}$); the holding check then moves the open gripper back to $12$\,cm above the target so that the wrist camera sees the bowl again. During SFT (\textbf{\cref{sec:setup}}), Turn~1 is masked from the loss. At Turn~2, with $b_{\mathrm{hold}} = \mathrm{False}$, the cell checks the holding flag (\texttt{if not robo.gripper\_state()[\textquotesingle{}holding\textquotesingle{}]:}), re-grounds the bowl on the wrist camera at $(226, 273)$ with offset $[0.0000, -0.0002, +0.0177]^\top$\,m, and re-grasps and lifts it ($b_{\mathrm{hold}} = \mathrm{True}$), before Turn~3 grounds the plate on the global camera at $(315, 317)$ and places the bowl.

\begin{figure}[!htbp]
  \centering
  \includegraphics[width=\textwidth]{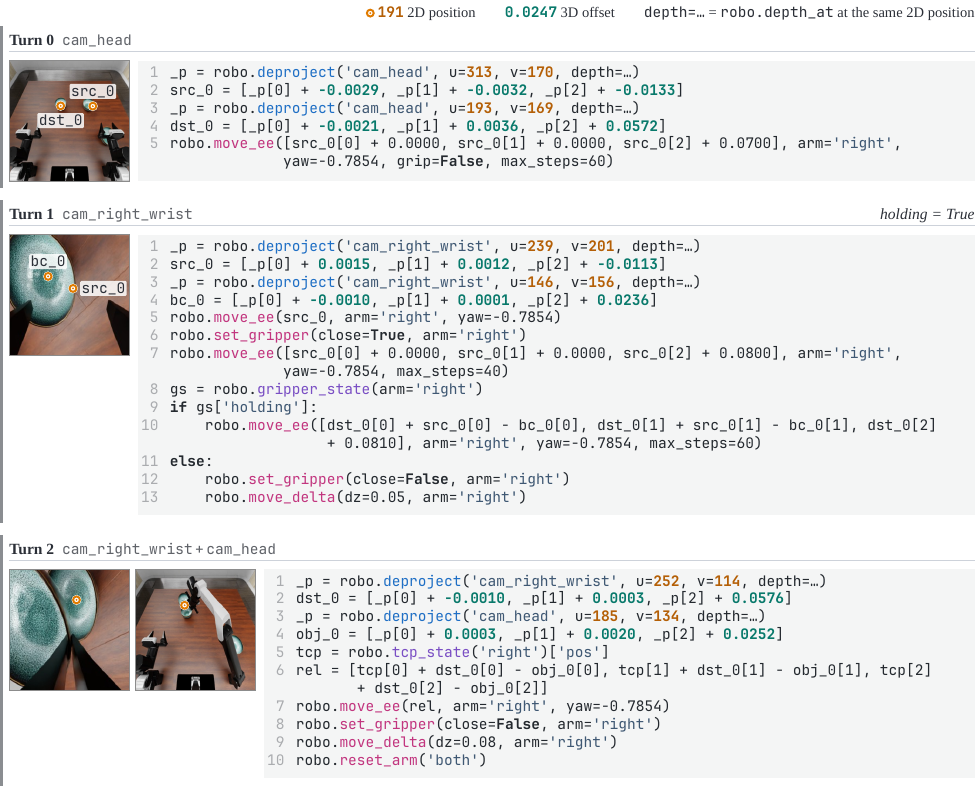}
  \caption{
  Synthesized normal training trajectory (7 turns) on bimanual \robodojo~\citep{chen2026robodojo} for the task ``Stack the three bowls together'' (Turns~0--2: the right arm moves the first bowl; continued in the next figure).}
  \label{fig:traj_examples_robodojo}\label{fig:traj_robodojo_norm}
\end{figure}

\begin{figure}[!htbp]
  \ContinuedFloat
  \centering
  \includegraphics[width=\textwidth]{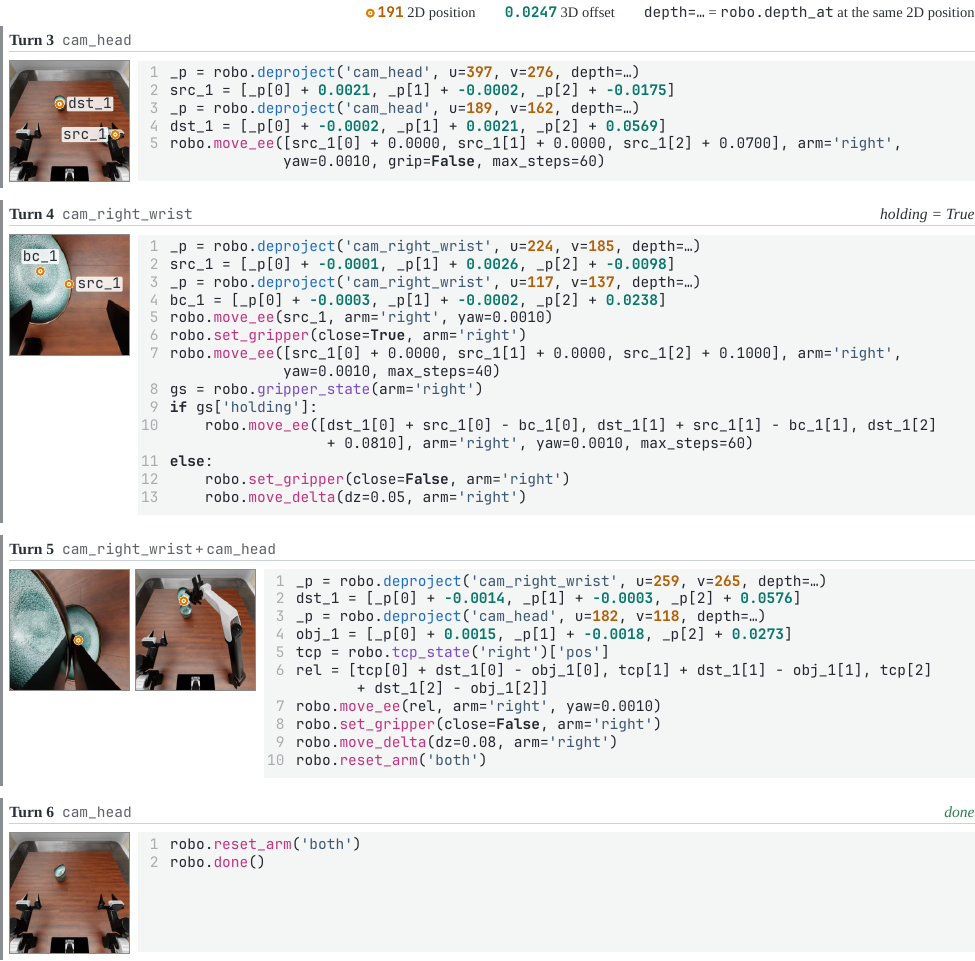}
  \caption{
  (Continued) Turns~3--6 of the normal trajectory: The right arm moves the second bowl and the episode ends.}
\end{figure}

\paragraph{Turn-by-turn walkthrough of bimanual \robodojo normal trajectory (\cref{fig:traj_examples_robodojo}).}
In the bimanual three-bowl stacking task, the normal trajectory completes across 7 turns, moving the other two bowls onto the base bowl one at a time. At Turn~0, the code engine grounds the first bowl (\texttt{src\_0}) at $(u^\star, v^\star) = (313, 170)$ with offset $[-0.0029, -0.0032, -0.0133]^\top$\,m and the base bowl (\texttt{dst\_0}) at $(193, 169)$ with offset $[-0.0021, +0.0036, +0.0572]^\top$\,m on the global camera, hovering the right arm $7$\,cm above \texttt{src\_0}. At Turn~1, switching to the right wrist camera, the cell re-grounds the rim at $(239, 201)$ and the bowl's center (\texttt{bc\_0}) at $(146, 156)$, grasps the rim, verifies holding via \texttt{if gs[\textquotesingle{}holding\textquotesingle{}]:}, and carries the bowl above \texttt{dst\_0}, a variable kept from Turn~0. At Turn~2, it grounds the base bowl on the wrist camera at $(252, 114)$ and the held bowl on the global camera at $(185, 134)$, moves the gripper by their difference, releases, and calls \texttt{robo.reset\_arm(\textquotesingle{}both\textquotesingle{})} to clear the workspace. Turns~3--5 repeat the same hover, grasp, and place pattern for the second bowl (global-camera 2D position $(397, 276)$, wrist-camera 2D position $(224, 185)$), and Turn~6 resets both arms and calls \texttt{robo.done()}.

\begin{figure}[!htbp]
  \centering
  \includegraphics[width=\textwidth]{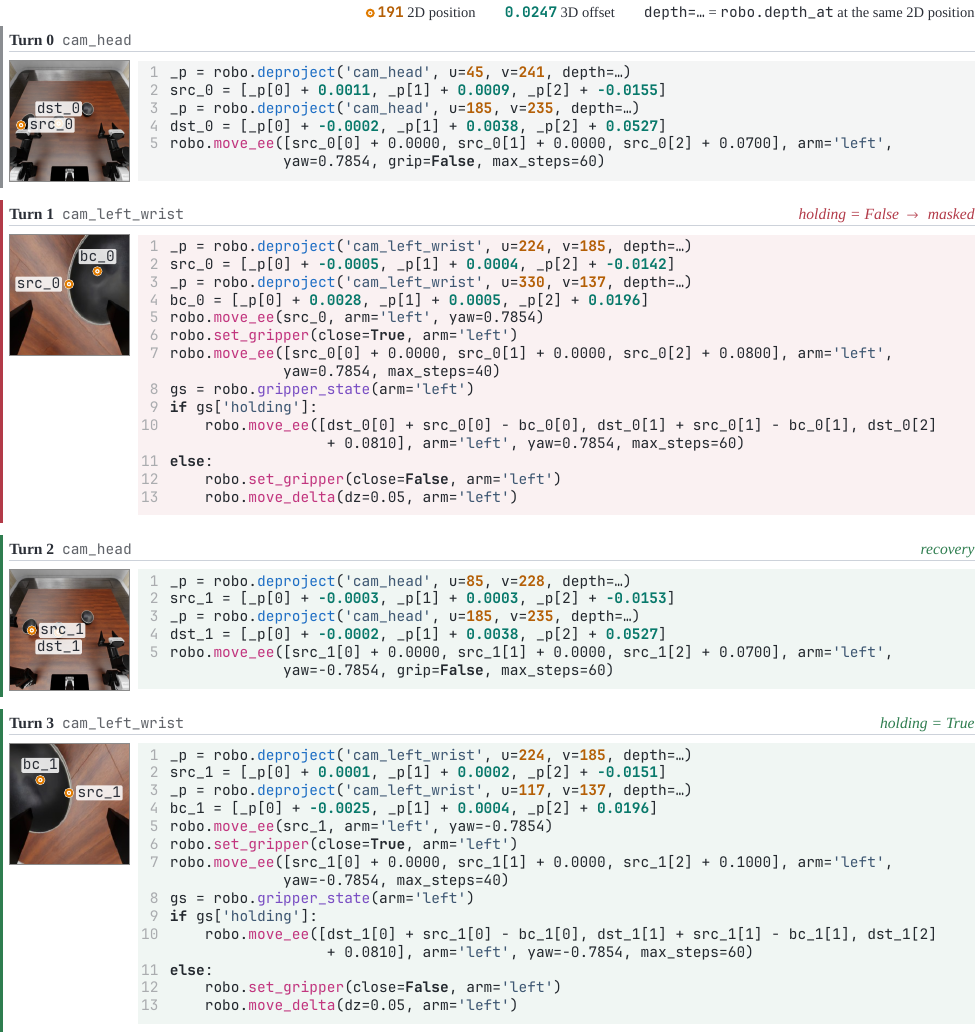}
  \caption{Synthesized recovery training trajectory (9 turns) on bimanual \robodojo~\citep{chen2026robodojo} for the task ``Stack the three bowls together'' (Turns~0--3; continued in the next figure), in which Turn~1 is perturbed and masked from the loss.}
  \label{fig:traj_robodojo_rec}
\end{figure}

\begin{figure}[!htbp]
  \ContinuedFloat
  \centering
  \includegraphics[width=\textwidth]{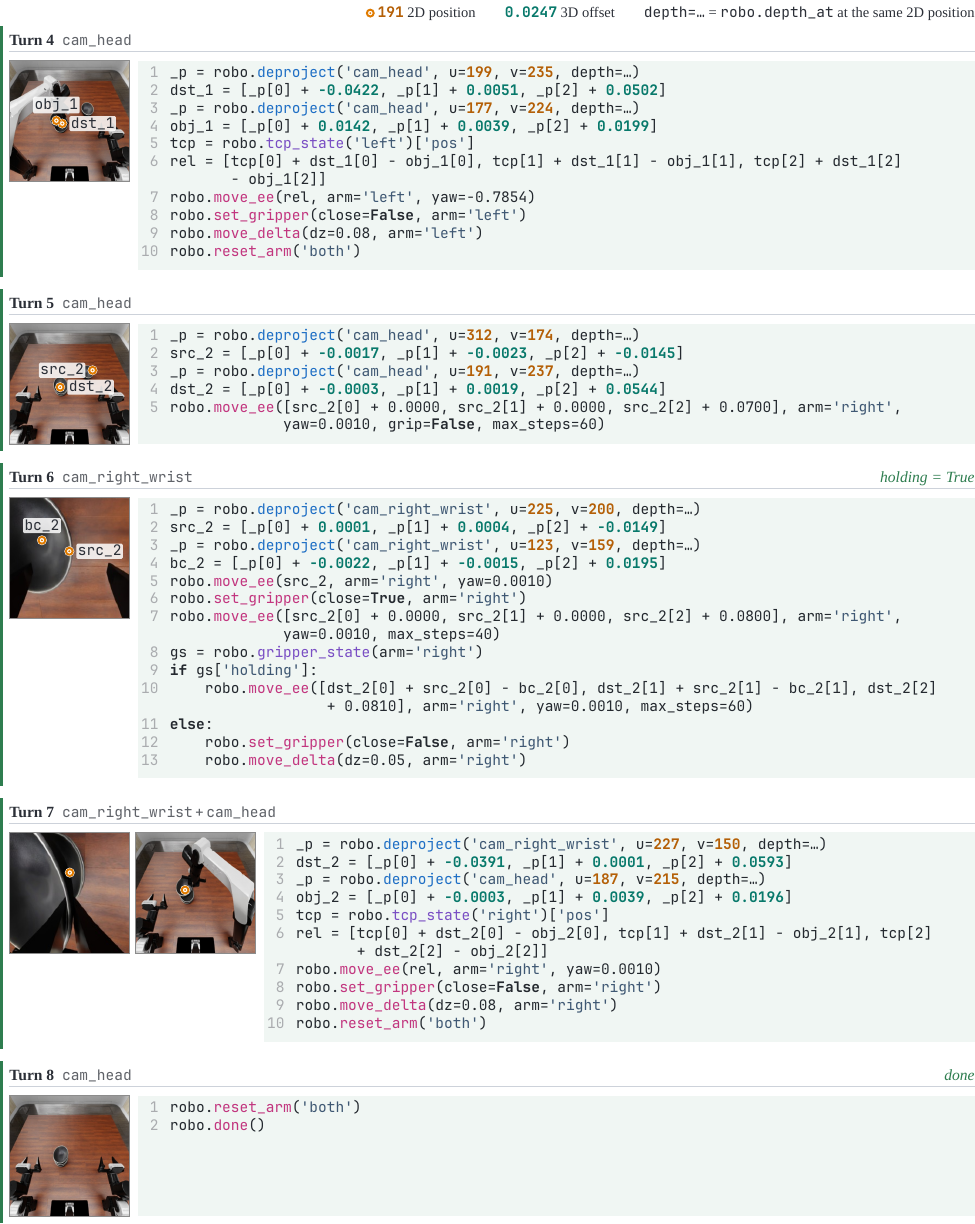}
  \caption{
  (Continued) Turns~4--8 of the recovery trajectory: The left arm places its bowl, then the right arm moves the last bowl and the episode ends.}
\end{figure}

\paragraph{Turn-by-turn walkthrough of bimanual \robodojo recovery trajectory (\cref{fig:traj_robodojo_rec}).}
In the bimanual recovery trajectory, Turn~0 grounds the first bowl (\texttt{src\_0}) at $(45, 241)$ and the base bowl (\texttt{dst\_0}) at $(185, 235)$ on the global camera and hovers the left arm. At Turn~1 (masked from the loss), a perturbation injected at the left-wrist grasp at $(224, 185)$ causes the gripper to miss ($b_{\mathrm{hold}} = \mathrm{False}$); the \texttt{else} branch of the holding check skips placement, reopens the gripper, and lifts it $5$\,cm to clear the view. At Turn~2, the cell re-grounds the bowl on the global camera at $(85, 228)$ and moves the left arm above it again; at Turn~3, it re-grounds the bowl on the left wrist camera at $(224, 185)$ with offset $[+0.0001, +0.0002, -0.0151]^\top$\,m and grasps it, and Turn~4 stacks it onto the base bowl (base bowl at $(199, 235)$ and held bowl at $(177, 224)$, both on the global camera) and resets both arms. Finally, Turns~5--7 ground the remaining bowl at $(312, 174)$ on the global camera and $(225, 200)$ on the right wrist camera, stack it with the right arm, and Turn~8 resets both arms and calls \texttt{robo.done()}.

\begin{figure}[!htbp]
  \centering
  \includegraphics[width=\textwidth]{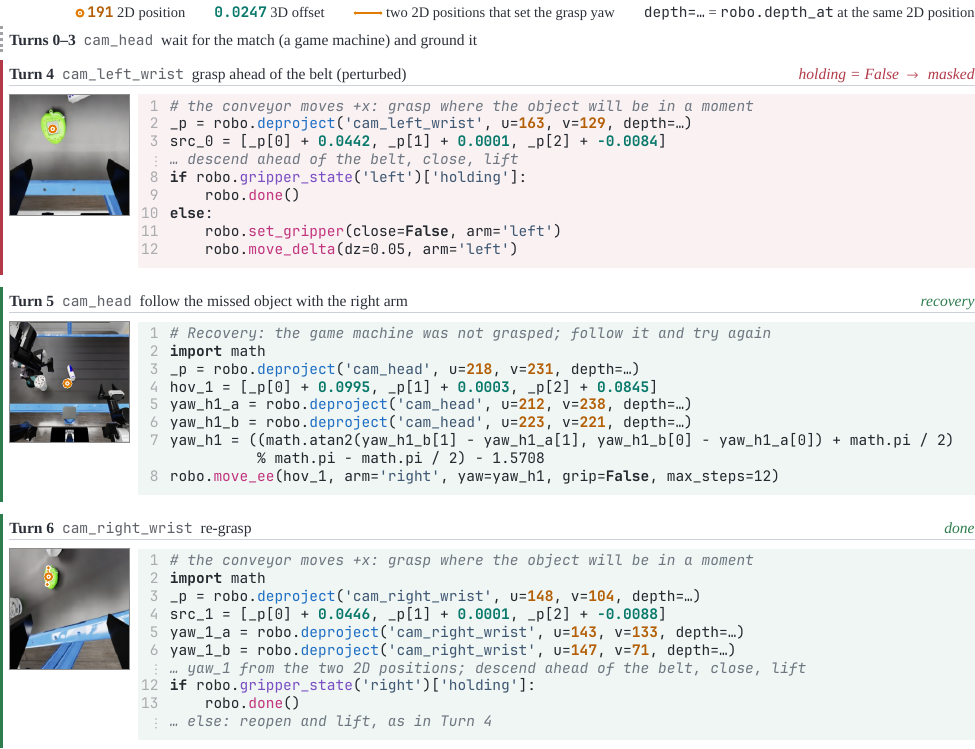}
  \caption{\footnotesize
  Synthesized recovery trajectory for the \robodojo task ``Remember the first object on the conveyor, then pick the matching object when it appears again,'' in which the grasp at Turn~4 is perturbed and masked from the loss.}
  \label{fig:recovery_example}
\end{figure}

Fig.\,\ref{fig:recovery_example} shows the recovery example of \cref{sec:recovery}, on a \robodojo task with a conveyor.

\clearpage

\section{Code Engine Example}
\label{app:engine}

\begin{figure*}[!htbp]
  \centering
  \includegraphics[width=\textwidth]{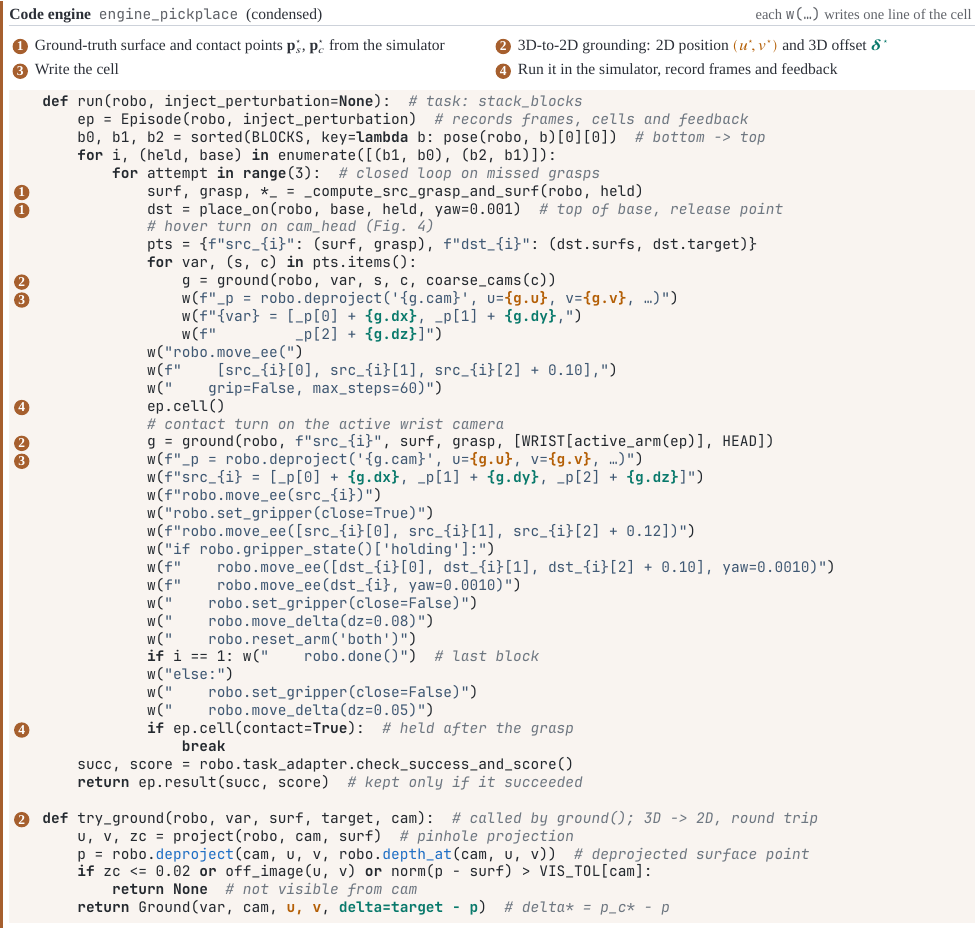}
  \caption{Code engine of \cref{fig:engine_template} (pick-and-place cluster, \robodojo stacking task), condensed from its source code, with Steps (1)--(4) as in \cref{sec:clustering}.}
  \label{fig:engine_example}
\end{figure*}

\cref{fig:engine_example} shows the code engine of \cref{fig:engine_template} (\cref{sec:clustering}), which writes the cells of the \robodojo stacking task.

\clearpage

\section{Real-World Setup}
\label{app:real}

\paragraph{Robot, cameras, and tasks.}
We use a Franka Research~3 arm with a Franka Hand, two side ZED~2i stereo cameras, and a wrist camera, on three tasks: \textit{Open} (``Open the top drawer, put the red eraser inside, and close the drawer.''), \textit{Put} (``Put the cucumber on the plate.''), and \textit{Stack} (``Stack the three blocks into a tower.''). Each turn, {\oursmodel} sees the rectified left images of both side cameras ($640\times360$) and the wrist image ($320\times180$) (\cref{fig:real_setup}).

\paragraph{Harness on the real robot.}
The three modules keep the same primitives as in simulation (\cref{sec:harness}). The \textit{3D vision solver} computes depth on the GPU server by semi-global block matching on each side camera's rectified stereo pair and deprojects the predicted 2D position with calibrated extrinsics; the wrist camera has no depth and serves as an extra view. The \textit{motion controller} sends Cartesian targets to the arm at $20$\,Hz inside a fixed workspace box, at most $8$\,cm/s, and stops when the arm stalls or ends more than $2$\,cm short of a target. The \textit{state manager} keeps the code history and its Python variables for each episode and returns the TCP position, gripper width, and holding flag after every cell.

\paragraph{Training data.}
We convert the teleoperated demonstrations into cells with the same 3D-to-2D contact grounding as in simulation (\cref{sec:grounding}): at each grasp, release, and drawer-contact event, the recorded TCP position gives the contact point; its projection gives the 2D position, snapped to the object that the base model points at; and the 3D offset from the deprojected surface point to the contact point is written into the cell.

\paragraph{Training.}
One model serves all three tasks: a new LoRA (rank $64$, $\alpha = 128$) on RynnBrain1.1-2B, trained for $500$ steps with $32$ samples per step and learning rate $3\times10^{-4}$ with cosine decay.

\begin{figure}[!htbp]
  \centering
  \includegraphics[width=\textwidth]{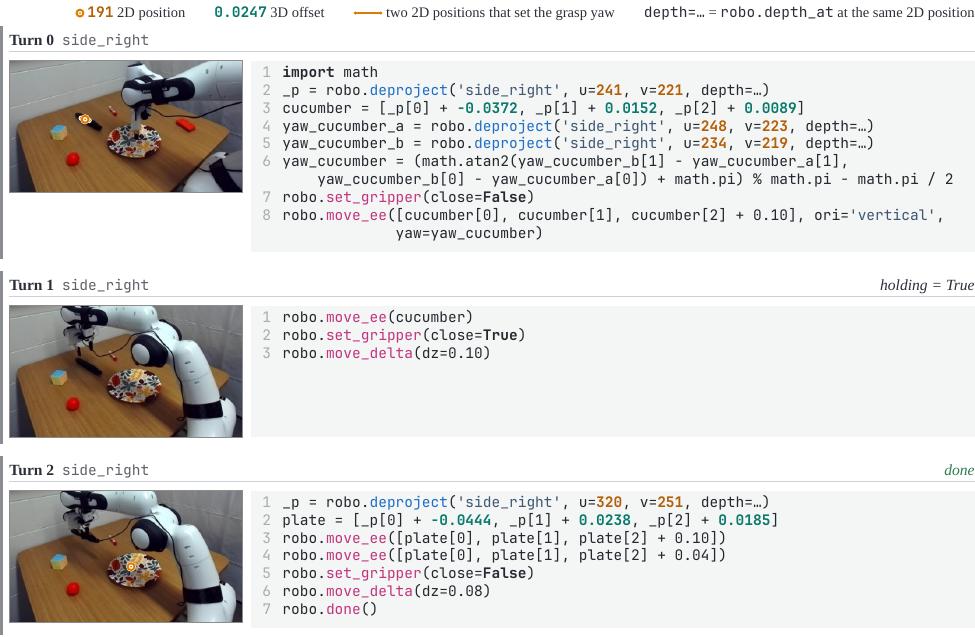}
  \caption{Real-world test episode (3 turns) of {\oursmodel} on \textit{Put} (``Put the cucumber on the plate''), with the right side camera frame that each cell points in, cropped to the table.}
  \label{fig:real_put}
\end{figure}

\paragraph{Test episodes.}
\textbf{\cref{fig:real_put,fig:real_open}} show one test episode of {\oursmodel} on \textit{Put} and on \textit{Open}, in the same format as the \textit{Stack} episode in \cref{fig:real_stack}. In the \textit{Open} episode, Turns~4 and~5 reuse the variables \texttt{gap} and \texttt{eraser} from earlier turns.

\begin{figure}[!htbp]
  \centering
  \includegraphics[width=\textwidth]{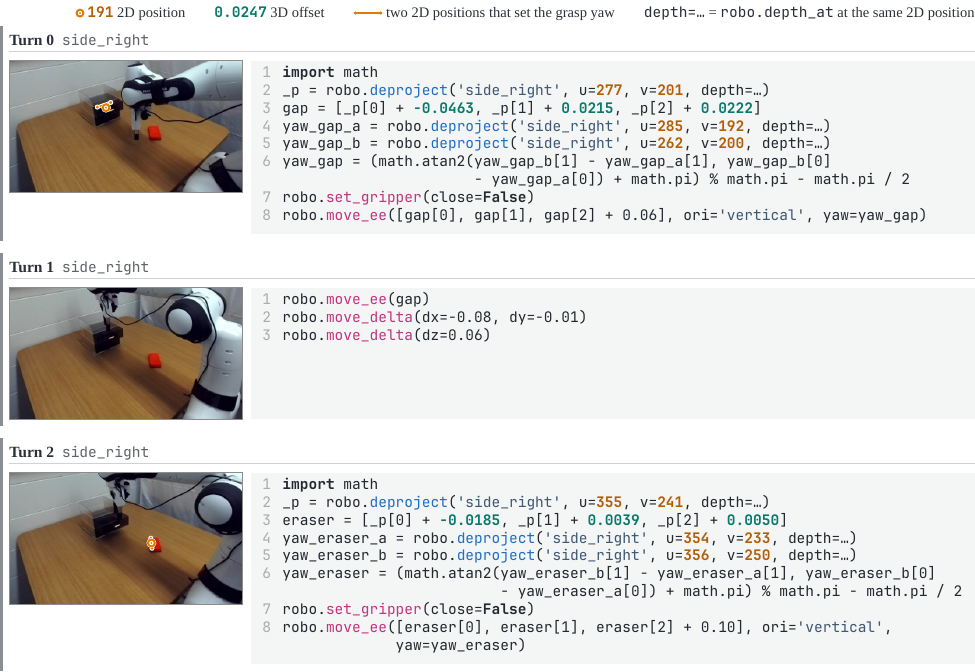}
  \caption{Real-world test episode (6 turns) of {\oursmodel} on \textit{Open} (``Open the top drawer, put the red eraser inside, and close the drawer''; Turns~0--2, continued in the next figure), in the format of \cref{fig:real_put}.}
  \label{fig:real_open}
\end{figure}

\begin{figure}[!htbp]
  \ContinuedFloat
  \centering
  \includegraphics[width=\textwidth]{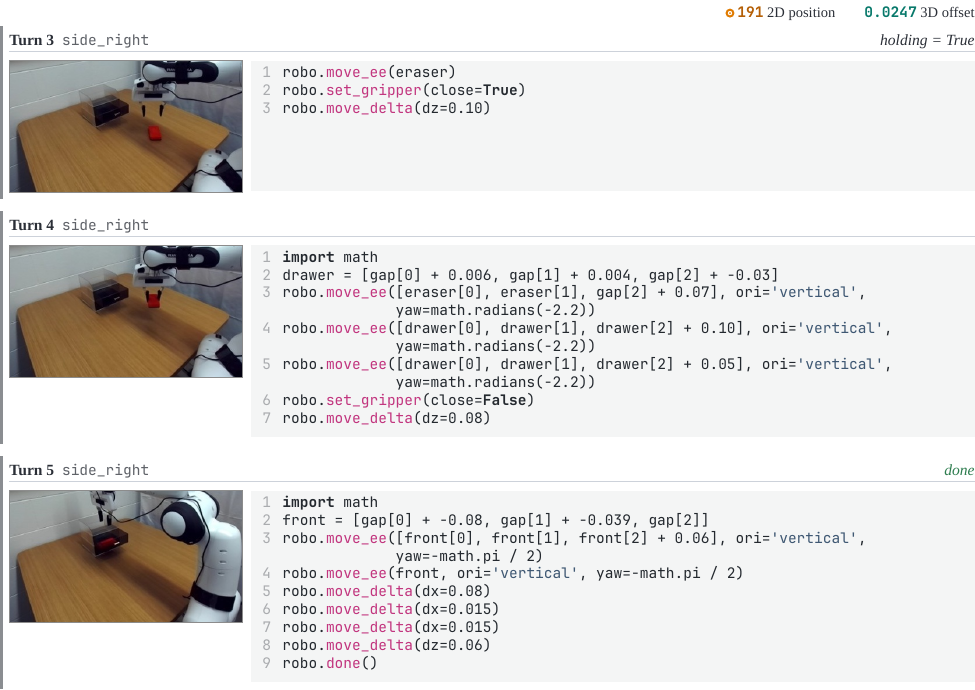}
  \caption{(Continued) Turns~3--5 of the \textit{Open} episode: The arm grasps the eraser, puts it into the drawer, and closes the drawer.}
\end{figure}

\end{document}